\documentclass[11pt]{article}
\usepackage[T1]{fontenc}
\usepackage[utf8]{inputenc}
\usepackage{lmodern}
\usepackage{textcomp}
\usepackage[margin=2.5cm]{geometry}
\usepackage{graphicx}
\usepackage{booktabs}
\usepackage{longtable}
\usepackage{pdflscape}
\usepackage[numbers,sort&compress]{natbib}
\usepackage[hidelinks]{hyperref}

\newcommand{\toolrepo}{\url{https://github.com/XHCFS/secondtake}}
\newcommand{\benchrepo}{\url{https://github.com/XHCFS/cavabench}}

\title{Judging lossy compression of calcium and voltage imaging against a second recording of the same activity}
\author{Saifelden Mohamed Ismail\\[2pt]
\small University of Bologna, Bologna, Italy\\
\small Correspondence: \texttt{saifeldenmi@gmail.com}}
\date{}
\begin{document}
\maketitle
\begin{abstract}
Lossy compression could shrink calcium and voltage imaging recordings, but no agreed test shows whether the analysis survives. Identical results are not a fair target: on simulated second recordings, Suite2p matched 2 to 46\% and CaImAn 54 to 78\% of their own cells at mask overlap 0.8.

A fair rule accepts a decoded recording when Suite2p, CaImAn and a fixed-mask analysis find it no further from the original than a simulated second recording, on nine non-inferiority conditions and a size condition over CaVaBench (48 public recordings, 12 labs). Stores are built from copies with twice the noise variance, as the rule requires. We apply it to secondtake.

On these copies of 40 held-out recordings, secondtake met all ten conditions at 20 times smaller, at the mask overlap of 0.8 fixed in advance, robust to leaving out each lab, resampling labs and requiring both repeats. Decoded movies kept more original cells than a second recording (Suite2p 32\% against 3\%, CaImAn 50\% against 29\%). On these recordings, at overlap 0.5 both conditions on cells found again missed, and most had few accepted cells. A prospective reading, frozen before any recording was analysed, on 39 recordings from 17 datasets that no design had seen, met all ten conditions, at overlaps of 0.8 and 0.5 and on the recordings with at least ten accepted cells.

Penalized matrix decomposition held one of nine conditions at 79 times and two at 20 times, x265 failed five at 20 times, and an Anscombe codec met the nine analysis conditions at 4.46 times.

The fair rule and CaVaBench give an open, reproducible test for lossy formats; among the codecs tested only secondtake met it at 20 times.
\end{abstract}

\section{Introduction}
Two-photon and one-photon fluorescence microscopes now record the activity of hundreds of neurons at video rate, and public archives such as DANDI hold large collections of these recordings in a shared format \citep{nwb}.
Analysis pipelines such as Suite2p \citep{suite2p} and CaImAn \citep{caiman} find the cells in each recording and extract their activity traces, and most of the stored bytes are spent on detector noise that these pipelines treat as noise.
The compression methods used in the field transform the pixel values so that the photon noise has a constant variance and then apply a general coder \citep{anscombecodec,atlab,lees2025}.
Low-rank decompositions of small patches reached compression rates of 20 to 300 times with minimal visible loss of signal \citep{pmd}.
A learned codec for functional imaging has been released with reported rates above 1,000 times \citep{necoda}.
Denoising networks remove independent noise from the same data \citep{deepinterpolation,deepcadrt,support} but are not designed as a stored format.

Video codecs predict each frame from earlier frames and from neighbouring pixels and spend bits only on what the prediction misses \citep{hevc}.
Imaging video suits this approach, because the field of view barely moves and the cells change brightness slowly against a fixed background.
A lossy store that keeps only the structure the analysis reads could be far smaller than one that keeps every noise sample.
Film coding already works this way in AV1, where the encoder removes the grain and sends a few parameters from which the decoder draws it again \citep{norkin2018}.
The question is what such a store must preserve, and how a decoded movie should be judged against the original.
Climate science faces the same question and asks that the effects of lossy compression be statistically indistinguishable from the natural variability of the climate system \citep{baker2016}.
For a recording of neurons, the matching reference is a second recording of the same activity.

We built a benchmark of 48 public recordings.
We then measured how often Suite2p and CaImAn repeat their own result on a second recording of the same activity.
A fair rule accepts a decoded recording when the analysis finds it no further from the original than a simulated second recording of the same activity.
secondtake passed this rule at 20 times smaller, while x265 and penalized matrix decomposition failed and the Anscombe codec reached 4.5 times.

\section{Methods}

\subsection{Data}
NWB files were read with h5py and remfile, and TIFF files with tifffile.
Recordings were copied from DANDI and Zenodo with the sample values of the frames that were kept unchanged, as 16-bit arrays of whole frames, and every source was openly licensed (CC-BY-4.0 or CC0-1.0).
Five of the source datasets are DANDI drafts (\texttt{000168}, \texttt{000347}, \texttt{000566}, \texttt{001430}, \texttt{002021}).
Draft files can change; the frozen checksums detect a change after the fact.
Each file was checked against the checksums frozen with the benchmark.
Some movies are cut, some keep one frame in several, and some keep one plane of a volume (Table~S9).
The Allen tuning movie is the series \texttt{MotionCorrectedTwoPhotonSeries}, and the ten GENIE test movies are \texttt{Registered movie 0}.
The guide of secondtake says that the lossy mode was tested only on raw recordings, before motion correction or denoising.
The benchmark movies include these motion-corrected and registered series, so the lossy tests reported here include them.
Table~S9 lists, for every recording, the dataset, the series, the plane kept, the frame step and the frames kept.
The studies that made the recordings are cited where the archives name them, for the benchmark \citep{zhang2023,geiller2020,evans2023,brezovec2024,tian2025,support} and for the validation set \citep{xue2022,schiavo2020,microns2025,scherrer2023,cowley2024,ling2023,theint2026}.
The split was fixed by lab before any compression was measured on a test lab, with 8 tuning recordings and 40 test recordings.
Of the test recordings, 33 came from two-photon microscopes and 7 from camera voltage imaging.
Two of the 33 were made with the laser blocked, because their indicator gives off light by itself \citep{dandi001559}.
The checksums of every file were locked when the benchmark was frozen and were checked again for this paper.

\subsection{Simulated second recordings}
For a recording $X$ we drew Gaussian noise $e$.
The two halves were $A_1 = X + e$ and $A_2 = X - e$.
Their noise is independent when the noise of $X$ is Gaussian, when the drawn covariance matches that of $X$, and when the two noise fields are jointly Gaussian \citep{fission}.
Estimating that covariance from the same movie leaves a further dependence.
Agreement of the variance of single pixels and of one block size does not by itself establish independence.
Gaussian fission is made for analog detectors with dense noise, and not for recordings that count single photons.
Every store was built from $A_1$ alone, and $A_1$ was the reference of every comparison.
$A_1$ has twice the noise variance of $X$.
The pairs of Table~\ref{tab:second} are two complete pairs, each with its own reference.
For the second store both comparisons are such complete pairs, and the store is compared with $A_1$ of the first one.
Halves of an unsigned recording that came close to zero were kept as signed values, so that no noise was cut off.
The corrected noise takes the variance of each pixel from third differences and the correlation between pixels from blocks of 16 by 16 pixels, as the median over the blocks, after subtracting in each block what pixels 6 to 8 apart still share.
What is shared over such distances stays in both halves, so the corrected second recordings can be more alike than two recordings would be.
Whether that remaining shared variation makes the rule stricter for segmentation, classification and deconvolution is not shown by these measurements.
The first noise model and its correction are described in Supplementary Note H.

\subsection{Analysis}
Suite2p 1.2 \citep{suite2p} and CaImAn from git commit \texttt{240e\-1f2e\-dbae\-fd8e\-6e03\-1100\-4dae\-df38\-695f\-49ca} \citep{caiman} were run with the same settings on the reference, on each decoded movie and on each simulated second recording.

Only the frame rate and the decay time of the indicator differed between recordings, and for the test half both were taken from the published metadata and the indicators' papers before any test recording was read.
The same calcium-oriented deconvolution and event definition were used on the voltage recordings.
Suite2p started from its default settings, with registration switched off, and ran on the CPU.
The size of its percentile filter was raised to at least 1, because a size of 0 is refused.
Movies were written as int16, and a uint16 movie with a value above 32767 was shifted down by 32768.
When Suite2p found no region, the movie was stored as one with no cell.
CaImAn was run with one parameter set for every recording: $p=1$, $nb=2$, $gSig=[5,5]$, $rf=25$, stride 10, $K=6$, greedy ROI initialization, merge threshold 0.85, only initialization, spatial and temporal downsampling 1, minimum SNR 2.5, correlation threshold 0.85, and no convolutional network.
All other parameters were the defaults of that commit.
It used two processes.
After initialization it refitted the components on the same movie and then evaluated them.
When CaImAn could not start on a small frame, the movie was stored as one with no component.
A Suite2p cell was a region the classifier accepted, and its trace was $F - 0.7 F_{\mathrm{neu}}$.
A CaImAn cell was a component its evaluation accepted, its mask was the pixels at least 0.2 of the footprint peak and above zero, and its trace was $C + Y_rA$ with neuropil set to zero.
The event measure uses the inferred spikes of each cell.
The threshold is 0.2 of the largest inferred spike of the reference trace, and the same threshold is applied to both traces.
Each sample above that threshold is counted, so consecutive samples count separately and the measure is of matched suprathreshold samples.
Those samples of two traces were matched one to one within one frame.
When neither trace has a sample above the threshold, the F1 score is 1.
Cells of two movies were matched one to one, highest overlap first, and a pair counted as the same cell when the intersection covered at least 0.8 of the union.
New cells are the unmatched accepted cells of the second movie divided by the accepted cells of the first, a share that can exceed 1 and that falls when a movie yields fewer detections.
For the first store traces and inferred events were compared on these pairs.
A second recording sometimes matched only a few cells at 0.8, so after that test we compared them on every pair that overlapped by at least 0.5, and all results of the second store use this reading.
A further measure did not depend on finding cells.
It used the Suite2p cell masks of the reference, took the sum of each mask with no neuropil subtraction, and correlated the traces read from both movies after averaging over 4 frames.
When the reference had no accepted cell, the measures of that program were left undefined and the recording was left out of them.
When the store yielded no usable trace or event value on a recording whose reference had a cell, the store was given 0.
When a program crashed on the store alone, the store was given 0 for the shares of cells found again, the correlations and the event F1 scores, and for new cells one more than the worse second recording.
When a program crashed on the reference or on a second recording, its measures were left undefined.

\subsection{The fair rule}
The strict rule asked for at least 98\% of the original's cells found again, no more than 2\% new ones, trace correlations of at least 0.99 and event F1 scores of at least 0.97.
For each recording and measure we took the store's value minus the mean of the two second recordings' values, signed so that higher is better.
Recordings in which a measure was not defined were left out of it and counted.
When the store yielded no value on a recording whose reference had a cell, the store was given 0.
A condition passed when the lower end of the 95\% bootstrap interval of the median over recordings (10,000 resamples) was at least $-0.02$ for shares of cells and event F1 scores and at least $-0.005$ for trace correlations.
The median size had to be at least 20 times smaller than raw.
A pass of the nine analysis conditions at another size is reported separately from this 20-times size condition.
Each condition is a one-sided non-inferiority test against the second recordings with a fixed margin, and all ten must pass.
That is an intersection-union test, so no correction for multiplicity is needed.
The margins of $-0.02$ and $-0.005$ were fixed on 26 December 2026, before any test recording was read.
They are conventions chosen before the test, not derived from a laboratory tolerance, and Table~S7 reports how often a second recording itself meets them.
A missed limit is a failure to show non-inferiority, and is not by itself evidence that a store is worse than a second recording.
Sizes are relative to the 16-bit samples of the recording.
Those of the first store count every number the decoder needs, at 16 bits a value or as the length of its zstd stream, and those of the second store are the sizes of its files.
After the corrected test we read the same tables in further ways that the rule had not asked for.
We left out each of the seven laboratories in turn, resampled whole laboratories, required both repeat comparisons to be defined, counted recordings on which all nine differences were defined and met their margins, and reported absolute recovery and new-cell fractions.
These readings use the corrected test at a mask overlap of 0.8, on $A_1$.

\subsection{secondtake}
The results reported here are for secondtake 0.1.0, tag \texttt{v0.1.0}, at \toolrepo.
A recording is cut into blocks of about 256~MB, and each block is stored on its own.
The mean and the noise level of every pixel are stored as two images, and the movie is centred and divided by its noise.
Two filters with three taps each, one along each image axis, then make the noise white.
Their taps are read from the differences between successive frames, which hold little of a slow signal.
In every patch of 32 by 32 pixels the components with a singular value above the edge of white noise \citep{marchenko1967} are stored as footprints and time courses and subtracted.
When the stored model exceeds its byte budget, the encoder raises the model quantization unit by 1.15 and drops weaker components until the model fits.
The remainder is filtered once more and goes through an orthonormal Haar transform over 8 frames, which gives four temporal bands.
Each value is rounded to a whole number of steps after one of 32 offsets is added, and the decoder subtracts the offset again.
The offsets are drawn from a seed of the block, and the decoder then maps the rounded values back through the stored distribution of the band.
The steps of the four bands have the fixed proportions 1.7, 2.3, 3.4 and 4.8 from the slowest band to the fastest, and one common factor is the smallest that brings the block to the requested size.
The whole numbers are coded with asymmetric numeral systems \citep{ans}, with probabilities computed from 43 points of the band's distribution that the file holds.
The decoder maps the values of a band back to that distribution \citep{dpq}, removes the rounding error along the stored footprints and undoes the transform and the filters.
The other version we tried drew its components from a smoothed movie, limited their number, and used one factor for a whole band in place of the map.
The second store was designed as a prototype in NumPy, and the files reported here were written by a C program.
Before any held-out recording was read with it, the program had to agree with the prototype on the 19 validation recordings under four conditions that were written down first.
The choice of the second store on 19 validation recordings, and the comparison of the program with its prototype, are in Supplementary Note H.

\subsection{Codecs judged under the rule}
\label{sec:today}
The Anscombe codec \citep{anscombecodec} maps the values to levels that are meant to lie half a noise standard deviation apart and stores the levels without loss.
We used its tables and counted its files with the coder of an earlier package \citep{atlab}, frame differences and zstd at level 19.
With the Blosc and zstd coder of its own documentation the same levels were a median 4.50 times smaller than raw, against 4.46.
Both need the conversion gain and the dark level of the detector, which we fitted to $A_1$ as a line through the noise variance of the pixels against their mean.
With these numbers its steps were a median 0.95 noise standard deviations of a pixel (range 0.50 to 1.96 over the recordings), because its smallest step is 0.31 times the gain, which is coarse where few photons fall on a pixel.
$A_1$ has twice the noise variance of the recording and so twice its gain, which makes these smallest steps 1.4 times coarser against the noise than they are on the recording itself.
We therefore added a codec with the same coder that rounds every pixel in steps of half its own noise.
It also stands in for the Anscombe codec on the one recording for which the fitted gain was not positive.
x265 ran in FFmpeg with 12 bits and the preset medium, at the best quality for which the file was at least 20 times smaller than raw, once on the scaled values and once on their Anscombe transform.
In the run reported here one check failed before any analysis was read.
The voltage recording with SomArchon holds whole numbers with a noise of 2.9 counts, so steps of half the noise cannot be made exactly and were 0.65 of it.
We read the codec with those steps as it ran and with this recording left unchanged, and it met the nine measures both ways.
Penalized matrix decomposition \citep{pmd} ran with the current program of its group (fastophys, commit 55e4ceb of 19 December 2026) and the settings of its two-photon pipeline, which are blocks of 32 by 32 pixels, at most 20 components in a block, its own test for when to stop and its temporal denoiser trained on the recording.
We judged it as it comes and once more with the most components for which the size was still at least 20 times smaller than raw.
Its size follows the formula of its paper, all values of the movie over the numbers in its two factors, which leaves out the positions of the components and is smaller than the file the program writes.
The program removes noise on purpose, so we also judged its movie with the missing noise drawn again from our noise model, which is our addition.
On three recordings the search for 20 times ran out of memory on a graphics card with 15~GB twice, and they are missing from that reading.
The earlier run of these codecs with the first noise is described in Supplementary Note H.

\subsection{Lossless baselines and the lossless codec}
The 8 lossless baselines were gzip \citep{gzip}, zstd at two settings \citep{zstd}, the Blosc and zstd codecs of Zarr, FFV1 \citep{ffv1}, JPEG XL \citep{jpegxl} and x265 in lossless mode \citep{hevc}, each checked by a SHA-256 round trip.
The Anscombe codecs were run as their documentation describes, with the conversion gain and offset estimated by the package's own estimator on the published recordings \citep{anscombecodec,atlab}.
The size comparison of those codecs used that estimator.
The later fair-rule run used a gain and dark level that we fitted, because the package estimator failed on the noisier copies (Section~\ref{sec:today}).
The first frame is predicted from the pixels to the left, above and above left, as in lossless JPEG \citep{locoi}, and its errors are stored with adaptive Golomb-Rice codes.
In every other frame a pixel is predicted from its mean over the last 8 frames plus a weighted sum of ten differences from that mean, six of them at neighbours in the same frame and four at the same pixel or its neighbours in the two previous frames.
The weights are fitted by least squares to frames 8 to 108 and are stored in the file only when they lower the estimated size.
The prediction errors are coded with asymmetric numeral systems \citep{ans}, using one adaptive table for each of 64 bins of brightness, because the photon noise grows with the brightness.
The decoder uses integers only.

\subsection{Held-out protocol}
The program, the settings of both analysis programs and the rule were frozen before any test recording was read.
The first store was run once on the test half.
The second store was run once on the test half with the noise drawn before its correction.
The same program was run again on the test half with the corrected noise.
These readings are repeated evaluation on a fixed benchmark.
The dates of these readings are in Supplementary Note H.

\subsection{Weak cells}
The simulated movies had 1000 frames of 64 by 64 pixels with white noise and one cell with a radius of 3.5 or 6 pixels, in the middle of a patch or on its corner, whose events decayed with a time constant of 6 frames.
The height kept by the store was measured by regression of the trace in the cell's mask on the true time course and averaged over 6 simulated movies for each case.
In the validation recordings the height kept was the covariance of a cell's trace in the store with its trace in the second recording, divided by the covariance of the original with the second recording.
It is a regression-based signal-retention measure: the slope of the trace over all frames, so an event that is delayed or smeared lowers it as well as one that is flattened.
On real recordings this ratio is read against a simulated second recording, and is not a measurement against known truth.
Noise that the two simulated recordings do not share does not move this ratio, and a check against the next frame of the second recording gave the same values within 2\% at 20 times smaller.
The same ratio was read on the 2\% of frames in which the second recording was brightest.
A trace was the mean of the cell's mask less the mean of a ring 3 to 8 pixels away.
Pixels shared with another cell were left out.
Cells were grouped by the variance of their signal over that of their noise, read from one half of the frames, and measured on the other half.
The noise is that of the simulated recording, which has twice the variance of the noise in the recording itself.
In a group every cell counts with its signal over its noise, so a cell that was quiet in the first half and active in the second weighs most in the weaker groups.
Three recordings were left out after we had seen their values, an unplanned exclusion, because the regions that Suite2p accepted there had a median size of one to three pixels and followed single bright frames \citep{dandi000249,dandi000289}.
The height kept when those three recordings are included is in Supplementary Note H.

\subsection{Speed}
Unless stated otherwise, speeds are pixels per second of processor time on one core of an AMD EPYC server that ran other work at the same time, with files read from and written to disk.
Those of the second store are medians of three runs.
The lossless codec and JPEG XL in FFmpeg 7.1 (libjxl 0.11) ran on one thread each, and system time and file access are included.
The speeds of the lossless codec, of JPEG XL and of the second store are these processor times on one core of that machine.
Our lossless codec ran on all 40 test recordings.

JPEG XL at effort 1 ran on 35 of them, and ours was the faster one in writing each of those 35.

At efforts 3 and 7 JPEG XL ran on the first 4 million pixels of each recording, because the whole test half would have taken it about an hour at effort 7.
On one whole recording its speed at effort 7 was within 2\% of that on the piece for writing and 15\% higher for reading.
On pieces that short our codec wrote 17 million pixels per second and JPEG XL at effort 1 wrote 12 million, because part of the work of both is done once per file.
We also measured the size with libjxl 0.13, on whole recordings at efforts 7 and 9, and at effort 10 on frames spread evenly over each recording, up to 4 million pixels, scaled to the whole recording by the size of the same frames in the version of the benchmark.
Every image was decoded and compared.
These runs were made on another machine, so their speed is only roughly comparable with the others.

\subsection{Use of AI programs}
AI agents worked on this project under written instructions of the author.
Claude (Anthropic, Opus 5.5 and Opus 5.6, with a small share of Haiku 5.5, Sonnet 5.5 and Fable 5.2) was used in the experimental design, to write and test the code, to run the analyses, to search the literature and to draft the text.
Gemini 4 Neon (Google, through Antigravity) proposed ideas, criticised claims and repeated results with code of its own, among them the verdict on the first store and the choice between the two versions of the second.
The two further programs for the verdict on the second store were written by two other Claude agents.
They share no code with the first program, but they come from the same kind of author.
All figures are plots that scripts in the repository draw from the result tables, and no image was made by a generative model.

\section{Results}

\subsection{Benchmark and lossless sizes}
\label{sec:lossless}
\begin{figure}[t]
\centering
\includegraphics[width=\linewidth]{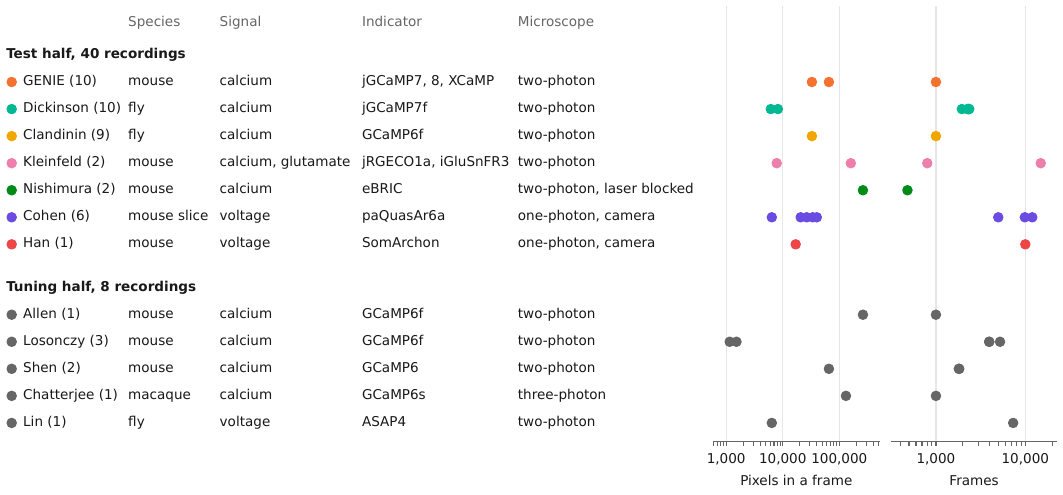}
\caption{\textbf{The 48 recordings of the benchmark.}
Each row is a lab with its number of recordings in brackets.
The plots on the right give the number of pixels in a frame and the number of frames of each recording on logarithmic axes, and recordings with the same value share a dot.
The recordings cover three species and three kinds of signal, with frames of 1,150 to 262,144 pixels and 480 to 14,873 frames.
The sources are cited in the text.}
\label{fig:benchmark}
\end{figure}

The benchmark holds 48 recordings from 12 labs on DANDI and Zenodo, covering fly, mouse and macaque, indicators of calcium, voltage and glutamate, and two-photon, three-photon and camera microscopes (Fig.~\ref{fig:benchmark}) \citep{dandi000728,dandi000566,dandi000347,dandi000625,dandi001430,dandi001565,dandi000168,dandi000727,dandi000454,dandi001559,zenodo8176722}.

\begin{figure}[t]
\centering
\includegraphics[width=\linewidth]{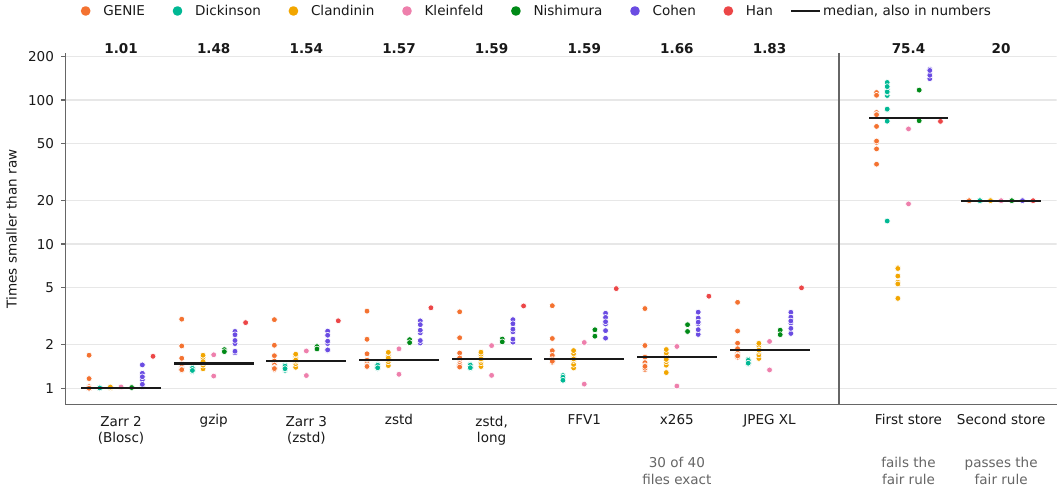}
\caption{\textbf{The size of the 40 test recordings under every codec.}
Each dot is one recording, coloured by lab, and shows how many times smaller than raw it becomes, on a logarithmic axis.
Lines and bold numbers are medians over the recordings.
The eight codecs on the left return every value exactly, and x265 is shown without the 10 recordings it did not return bit for bit.
The two stores on the right are lossy and are marked with their verdict under the fair rule.
The lossless sizes are those of the published test recordings, and the lossy sizes are those of $A_1$, the recording with added noise.
The held-out lossy test compressed $A_1$.
The Blosc median in this figure is the byte-input baseline of 1.01 times. The typed 16-bit rerun is 1.40 times (Section~\ref{sec:lossless}).
The sizes of the first store count every number its decoder needs and are not those of finished files.
The second store was asked for 20 times, and its finished files are 20.00 to 20.02 times smaller than raw.
No exact codec made any recording 5 times smaller.}
\label{fig:ratios}
\end{figure}

We measured 8 lossless compressors, among them JPEG XL \citep{jpegxl}, FFV1 \citep{ffv1}, x265 \citep{hevc} and zstd \citep{zstd}, and the 2 Anscombe codecs used in the field \citep{anscombecodec,atlab} on all 48 recordings.
JPEG XL was the best lossless baseline on 37 of the 40 test recordings, with a median of 1.83 times smaller than raw (Fig.~\ref{fig:ratios}).
x265 in lossless mode did not return 10 of the 40 test recordings bit for bit.
Those ten failures are the recordings of dataset 001565.
The typed 16-bit Blosc rerun is 1.40 times (Supplementary Note H).
The Anscombe codecs round the values and are not lossless.
They reached medians of 6.2 and 4.6 times smaller than raw on the test half, and their noise estimator failed on 4 test recordings.

Our lossless codec returned all 8 tuning recordings and all 40 test recordings bit for bit.
On the test half it was a median 1.01 times smaller than the best baseline of each recording (95\% interval 0.99 to 1.02, range 0.92 to 1.09) and was the smaller one on 25 of 40.
Its median size was 1.87 times smaller than raw, against 1.83 for JPEG XL.
The rest of the lossless comparison is in Supplementary Note H.

\subsection{Suite2p and CaImAn do not repeat their own result}
The simplest demand on a lossy file is that the analysis gives the same answer as on the original.
We wrote it as a strict rule, under which Suite2p has to find the same cells with the same traces and events (Methods).
A near-lossless mode at 2.95 times smaller than raw passed this rule on the Allen tuning recording \citep{dandi000728}, and stronger rounding failed it.
The programs themselves set this limit, because both changed their answer when only the noise of a recording changed.

We simulated pairs of recordings of the same activity by adding a draw of a recording's fitted noise to one copy and subtracting it from another, which gives two halves with independent noise when the assumptions of the second-recording construction hold \citep{fission}.
Suite2p and CaImAn were run on both halves of two such pairs for each tuning recording (Table~\ref{tab:second}).
On the Allen recording Suite2p found only 2 to 6\% of the first half's cells again in the second half at a mask overlap of 0.8, and CaImAn found 54 to 55\%.
On the Shen recording \citep{dandi001430} these shares were 42 to 46\% and 72 to 78\%.
On the macaque recording \citep{dandi000347} neither program found more than two cells again.
A rule that compares a store with the original alone therefore asks for more agreement than a second recording could give.
The 40 test recordings, analysed later with the first store, showed the same disagreement (Supplementary Note G).
The overlap of 0.5 on the tuning half is in Supplementary Note H and Table~S5.

\begin{table}[t]
\caption{Agreement between two simulated recordings of the same activity on the tuning half.
Each entry gives the two pairs of halves, built from two independent noise draws.
Cells is the number of cells the program accepted in the first half of each pair.
Again is the share of these cells found in the second half at a mask overlap of at least 0.8, and new is the number of other cells in the second half divided by the cells of the first.
The last column is the correlation of traces read from both halves with the same masks, averaged over 4 frames.
A dash stands where the program accepted no cell in the first half.
The second recordings carry the corrected noise (Methods).
On the three small photon-counting recordings \citep{dandi000625} the programs accepted four cells in total in the six first halves, so they are not listed.}
\label{tab:second}
\resizebox{\linewidth}{!}{%
\begin{tabular}{lrrrrrrr}
\toprule
 & \multicolumn{3}{c}{Suite2p} & \multicolumn{3}{c}{CaImAn} & Same masks \\
Recording & Cells & Again & New & Cells & Again & New & Correlation \\
\midrule
Allen, mouse, calcium & 95, 104 & 0.06, 0.02 & 1.04, 1.02 & 180, 183 & 0.54, 0.55 & 0.48, 0.46 & 0.92, 0.92 \\
Shen, mouse, calcium & 33, 35 & 0.42, 0.46 & 0.58, 0.49 & 107, 113 & 0.78, 0.72 & 0.27, 0.32 & 0.97, 0.96 \\
Shen, other file & 0, 2 & --, 0.00 & --, 0.50 & 17, 18 & 0.65, 0.56 & 0.24, 0.22 & --, 0.89 \\
Macaque, calcium & 16, 21 & 0.00, 0.10 & 1.06, 0.38 & 8, 10 & 0.00, 0.10 & 1.12, 0.90 & 0.46, 0.49 \\
Fly, voltage & 71, 50 & 0.24, 0.18 & 0.76, 1.16 & 1, 2 & 1.00, 0.50 & 1.00, 0.00 & 0.99, 0.99 \\
\bottomrule
\end{tabular}}
\end{table}

\subsection{secondtake meets the fair rule at 20 times on the 40 held-out recordings}
\label{sec:second}
The second store was then run on $A_1$ of the 40 test recordings.
The held-out lossy test compressed $A_1$, the recording with added noise.
The program, the settings of both analysis programs and the rule were frozen before any of these files was read with it (Methods).
The first store is reported in Supplementary Note G.
The first run of the second store, the 40-times reading and the correction of the noise are in Supplementary Note H.
All results below come from this second run.
This second run is a further reading of the same 40 recordings.
The size of 40 times was not run with the corrected noise and is untested under it.

\begin{figure}[t]
\centering
\includegraphics[width=\linewidth]{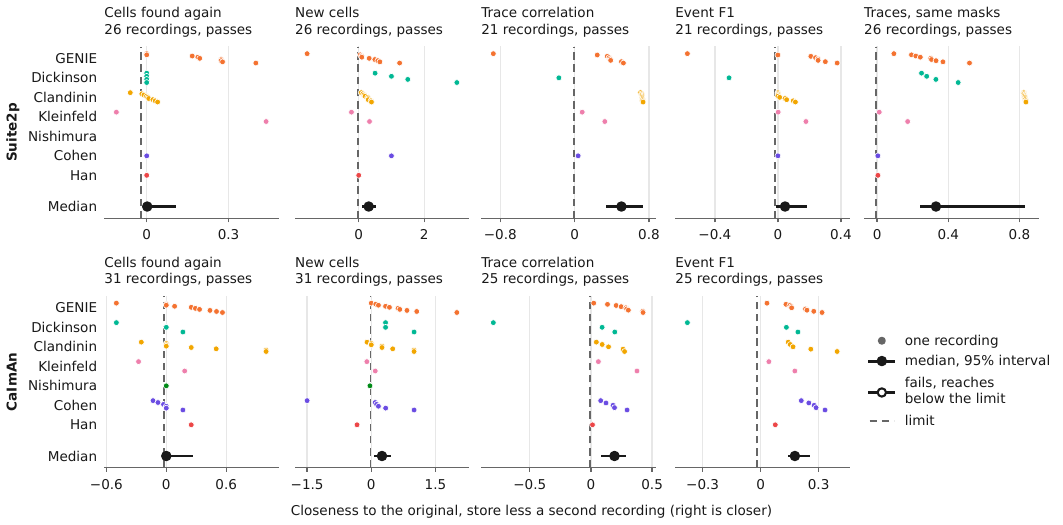}
\caption{\textbf{The second store at 20 times smaller than $A_1$ on the test half, recording by recording, with the corrected noise.}
Every store here was built from $A_1$, the recording with added noise.
Each panel is one of the nine measures of the analysis.
A dot is one test recording, in the row and colour of its lab, and gives the store's value less the mean of two simulated second recordings.
The sign of new cells is turned, so that further right is closer to the original in every panel.
The lowest row is the median over recordings with its 95\% bootstrap interval (10,000 resamples), and the dashed line is the limit.
All nine medians and their intervals lie at or above the limit, while single recordings with few cells lie far on either side of it.}
\label{fig:second}
\end{figure}

At 20 times smaller than $A_1$ all ten conditions held again (Table~\ref{tab:look}, Fig.~\ref{fig:second}).
In the median recording the decoded movie was at least as close to the original as a second recording in all nine measures.

A second program for the verdict, with its own matching of cells and written from the rule alone, gave the same result for every condition at both sizes.

\begin{table}[t]
\caption{The second store and two codecs on the 40 test recordings, with the corrected noise.
Each entry is the median over recordings of the store's value less the mean of two independent second recordings, with its 95\% bootstrap interval, and higher is better.
A measure passes when the lower end of its interval is not below the limit, and entries that fail are marked with an asterisk.
Used is the number of recordings on which the original has the cells a measure needs.
The Anscombe codec has the conversion gain and dark level that we fitted to each recording, and x265 codes the values themselves at the best quality that is at least 20 times smaller than raw.
Sizes are medians over the files of $A_1$, the noisier copy of each recording from which every store was made.}
\label{tab:look}
\centering
\resizebox{\linewidth}{!}{%
\begin{tabular}{llcrrrrr}
\toprule
 & & & \multicolumn{2}{c}{Second store} & Anscombe & x265 & \\
Program & Measure & Used & 20 times & 10 times & codec & 20 times & Limit \\
\midrule
CaImAn & cells found again & 31 & 0.000 (0.000 to 0.250) & 0.097 (0.000 to 0.250) & 0.000 (0.000 to 0.098) & 0.000 (0.000 to 0.000) & $-0.02$ \\
CaImAn & new cells & 31 & 0.250 (0.104 to 0.424) & 0.259 (0.167 to 0.375) & 0.125 (0.000 to 0.333) & $-0.118$ ($-0.375$ to 0.000)* & $-0.02$ \\
CaImAn & trace correlation & 25 & 0.193 (0.092 to 0.275) & 0.202 (0.095 to 0.331) & 0.208 (0.093 to 0.354) & 0.163 (0.070 to 0.309) & $-0.005$ \\
CaImAn & event F1 & 25 & 0.177 (0.151 to 0.249) & 0.237 (0.212 to 0.357) & 0.272 (0.217 to 0.399) & 0.165 (0.057 to 0.246) & $-0.02$ \\
Suite2p & cells found again & 26 & 0.002 (0.000 to 0.103) & 0.153 (0.036 to 0.352) & 0.005 ($-0.014$ to 0.583) & 0.000 ($-0.416$ to 0.000)* & $-0.02$ \\
Suite2p & new cells & 26 & 0.305 (0.144 to 0.493) & 0.420 (0.254 to 0.693) & 0.475 (0.111 to 0.875) & $-0.658$ ($-2.361$ to 0.477)* & $-0.02$ \\
Suite2p & trace correlation & 21 & 0.504 (0.351 to 0.723) & 0.577 (0.441 to 0.868) & 0.524 (0.393 to 0.570) & $-0.042$ ($-0.053$ to 0.315)* & $-0.005$ \\
Suite2p & event F1 & 21 & 0.045 (0.000 to 0.178) & 0.122 (0.056 to 0.271) & 0.099 (0.000 to 0.506) & $-0.228$ ($-0.889$ to 0.166)* & $-0.02$ \\
Same masks & trace correlation & 26 & 0.331 (0.250 to 0.824) & 0.374 (0.274 to 0.904) & 0.348 (0.245 to 0.482) & 0.129 ($-0.005$ to 0.241) & $-0.005$ \\
\midrule
 & times smaller than raw & 40 & 20.01 & 10.00 & 4.46 & 20.09 & \\
\bottomrule
\end{tabular}}
\end{table}

We then read the corrected tables in the further ways named in the Methods.
All nine conditions held at 20 times and at 10 times after each of the seven laboratories was removed in turn.
At 20 times the lower bound for CaImAn recovery was zero in every omission, above the $-0.02$ limit, so no verdict changed.
All nine lower bounds met their limits at both rates in 10,000 resamples of seven laboratories, keeping all recordings of each selected lab.
At 20 times the 95\% intervals for the recovery differences were 0 to 0.191 for Suite2p and 0 to 0.250 for CaImAn.
The verdicts held, though only five to seven labs contributed to each endpoint.
Requiring both repeat comparisons reduced the recovery samples from 26 to 24 for Suite2p and from 31 to 27 for CaImAn.
At 20 times the CaImAn recovery difference had a median of 0.083 and a 95\% interval of 0 to 0.250.
All nine conditions still held at both rates.
Only 16 of 40 recordings had all nine differences defined at either rate.
Among those same 16, nine met all nine individual margins at 20 times and eleven at 10 times.
This leaves the pooled verdicts unchanged and limits what they say about individual recordings.
On the eligible recordings, the median share of Suite2p cells found again was 3.13\% in a second recording, 31.66\% in the store at 20 times and 55.06\% at 10 times (26 recordings).
The median share of new Suite2p cells was 68.63\%, 40.35\% and 27.43\%.
For CaImAn the shares found again were 28.95\%, 50.00\% and 50.00\%, and the new-cell shares were 66.67\%, 33.33\% and 16.67\% (31 recordings).
Both fractions use the reference cell count as denominator, so fewer new cells can reflect fewer detections.
These descriptive comparisons leave the paired-difference verdicts unchanged.

We also ran the frozen store on the 40 published test recordings themselves, without added noise, under a rule written before the run that asked for a description and set no pass or fail, because no second recording at the noise of the published recordings exists.
The program, the settings of both analysis programs and the frame steps were those of the test above, and every recording was read once with no crash.
At 20 times smaller than raw the pixel noise of the decoded movies was a median 1.001 times the original's and the variance of cell traces 1.003 times.
Suite2p found a median 39\% of its cells again at a mask overlap of 0.8 (95\% interval 15 to 48\%, 34 recordings with cells), against 32\% on the noisier copies, and CaImAn 35\% (10 to 50\%, 34 recordings), against 50\%.
At an overlap of 0.5 the shares were 53\% and 60\%, against 50\% and 67\%.
The median correlation of matched traces was 0.87 for Suite2p and 0.93 for CaImAn, against 0.78 and 0.94.
The two readings are not over the same recordings, because more of the published recordings than of the noisier copies held cells, so these medians describe the store on the published recordings and are not a paired comparison.

A prospective reading, on 39 recordings from 17 datasets that no design had seen, met all ten conditions.
Before any of them was analysed, a rule fixed the store, the pipeline of the corrected test, the noise draws, the ten conditions and the readings beside the verdict, and a list of the recordings was fixed by hash.
The list holds every recording of a search of public archives that could be judged from its metadata, from 17 datasets that neither the benchmark nor the validation set uses, although one laboratory, the Cohen laboratory, also gave test recordings: 9 two-photon calcium, 3 two-photon voltage, 2 confocal and 25 camera recordings.
Seventeen others were left out by three reasons named in the rule: a sensor that does not report calcium or voltage, values of 8 bits, or no stated frame rate.
CaImAn could not run on the reference of four large recordings, which were left out of its measures as the rule says, and the result was read once.
The files were 20.00 to 20.04 times smaller than raw.
All nine analysis conditions held at a mask overlap of 0.8, and the four that depend on the overlap held at 0.5 as well.
Suite2p found more of the original's cells again than a second recording did, by a median of 0.198 (95\% interval 0.157 to 0.300, 31 recordings), and CaImAn by 0.063 (0.014 to 0.119, 34 recordings).
On the recordings where a program accepted at least ten cells, 19 for Suite2p and 23 for CaImAn, all nine measures held, and so they did on the 25 camera recordings alone.
On the nine two-photon calcium recordings alone, the cells Suite2p found again (median 0.281, 95\% interval $-0.383$ to 0.540) and its event F1 missed their limits.
The rule, the list with the archive of every recording, and both readings are in the benchmark repository (results/fresh).

\subsection{Codecs in use under the same rule}
The codecs used today were judged by the same rule on the same recordings.
The Anscombe codec is made to round the values in steps of half their noise \citep{anscombecodec,atlab}.
With a gain that we fitted its steps were a median 0.95 times the noise of a pixel (Methods), and it met all nine measures at a median 4.46 times smaller than raw.
Rounding every pixel in steps of half its own noise also met all nine measures, at 3.77 times.
The paired comparison with the Anscombe codec is in Supplementary Note H.
The second program for the verdict agreed on both codecs.
The video codec x265 \citep{hevc} at 20 times smaller than raw failed five of the nine, both on the values and on their Anscombe transform (Table~S3).
Penalized matrix decomposition \citep{pmd} was judged by the same rule in three ways (Table~S10).
With its default settings its files were a median 79 times smaller than raw (95\% interval 63 to 90), and one of the nine conditions held.
With the most components for which the size stayed at least 20 times smaller than raw, it was a median 20.9 times smaller and two conditions held, on the 36 recordings for which this search fitted in memory.
With its defaults and the noise it removes drawn again from our noise model, two conditions held.

\subsection{Where the verdict is weak}
A second recording itself agreed with the original on few cells at the mask overlap of 0.8 that the rule asks for, a median of 3.1\% of those of Suite2p (26 recordings) and 29\% of those of CaImAn (31 recordings), as the mean of the two pairs.
At an overlap of 0.5 these medians were 52\% and 62.5\%.
With cells matched at 0.5, which we had not planned, a store has to reach more, and two of the four measures that depend on the overlap missed their limit (Table~S6).
The shares of cells found again had a median difference of 0.000 in both programs, with 95\% intervals of $-0.024$ to 0.021 for Suite2p and $-0.083$ to 0.112 for CaImAn, where the limit is $-0.02$.
The new cells of both programs held.
The miss of Suite2p came from nine fly recordings of one lab \citep{dandi000727}, and without them its cells found again held (0.000, 0.000 to 0.178).
We put one of the two second recordings, drawn by chance for each recording and program, in the place of the store and repeated this 2,000 times.
All nine measures held in 39 of these draws at the overlap of 0.8 and in 21 at 0.5, and on the validation recordings in 15 and 2 (Table~S7).
A store that is only as good as a second recording therefore rarely passes, which is low power of this rule at equality (Table~S7).

The rule speaks about the median recording, and single recordings fell short of it.
For the cells CaImAn found again the store was within the limit on 24 of 31 recordings, and for the other eight measures on 84 to 100\% of them.
The test half is dominated by recordings with few accepted cells.
Suite2p accepted no cell in 14 of the 40 originals and CaImAn none in 9, and where CaImAn accepted any the median was 3.
Suite2p accepted ten or more cells in 14 of the 40, nine of which are the fly recordings where it did not mark neurons, and CaImAn in 3.
A reading of the recordings with at least ten accepted cells was named on 29 December 2026 as a reading beside the verdict, and the numbers of that reading on the test half were computed after the corrected look.
In that unplanned reading at 20 times, all five conditions on Suite2p and the fixed masks held on the 14 recordings, while the cells that CaImAn found again missed the limit on the 3 recordings (median 0.184, 95\% interval $-0.133$ to 0.503).
We had fixed in advance that the 31 two-photon recordings and the 7 camera voltage recordings would also be read separately, beside the verdict.
The camera recordings missed two of them, the cells CaImAn found again (median 0.000, 95\% interval $-0.083$ to 0.167) and its new cells (0.125, $-0.333$ to 0.336).
Suite2p accepted cells in only two of these seven, so the data do not support a claim for camera voltage recordings alone.
The further readings of overlap 0.5, the validation recordings, the fly recordings and the two-photon subset are in Supplementary Note H.

\subsection{Is the simulated second recording fair}
The second recordings behind these results are simulated.
We compared them with partly real ones on seven recordings of mouse neurons from one laboratory that two detectors had made at the same time \citep{deepcadrt,zenodo6321543}.
The second detector received nine times as much light, and we added noise to its movie until it was as noisy as the simulated second recording (Supplementary Note 5).
Of the noise of these partly real second recordings, 93 to 95\% is drawn.
At 20 times smaller than raw the medians of all nine measures were within the limits against these recordings (Table~S8).
The simulated second recordings agreed with the original at least as well as the real ones on eight measures, which makes the rule stricter there.
They were too lenient on the ninth, the new cells of CaImAn, of which they gave more than the real ones did (median difference $-0.200$, 95\% interval $-0.287$ to $-0.126$).

\subsection{Weak cells and decoding}
Cells too weak to be stored as a component of their own were flattened by the coarse step.
In simulated recordings with known activity, a cell whose peak was 0.7 times the pixel noise lost 13 to 15\% of its height when it was small or lay on the corner of a patch, and none when it was large and centred.
At a peak of 1.5 times the noise only a small cell on a corner lost height, by 9\%.
On the validation recordings we measured the same loss in the cells that Suite2p accepted, against a second recording whose noise neither the store nor the original had seen.
At 20 times smaller than raw, after the unplanned exclusion of three recordings, cells whose signal had more variance than the noise of their trace kept a median 99.8\% of this signal-retention measure (95\% interval 99.5 to 100.0, 10 recordings).
Cells with a quarter to all of that variance kept 96.7\% (95.0 to 98.6, 5 recordings), and weaker cells 96.3\% in the 3 recordings that had at least five of them.
Most of these weaker cells came from one recording \citep{dandi000402}, where they kept 91.2\%.
The loss was larger where it matters most, on the 2\% of frames in which a cell was brightest.
There the three groups kept 98.3\% (96.7 to 99.8), 91.9\% (89.4 to 97.0) and 90.3\%.
At 40 times the medians were 99.0\%, 88.8\% and 84.4\% over all frames and 96.0\%, 77.6\% and 75.8\% on the brightest ones.
Long recordings that keep only the components above the noise are reported in Supplementary Note I.

The C library has a documented file format, and a decoder built with other compilers and settings returned the same samples.
Files written on one machine decoded to identical movies on another for all 19 recordings.
On one shared core it encoded the Allen tuning recording at 13.6 million pixels per second and decoded it at 56.3 million (medians of three runs), where a 512 by 512 recording at 30 frames per second needs 7.9 million, and it used at most 116 MB of memory.

It was faster than JPEG XL at all three settings we timed (Methods).
Over the test half it wrote 50 million pixels per second of processor time and read 45 million, in at most 12~MB of memory.
JPEG XL wrote 0.9 million and read 6 million at effort 7, the setting of the benchmark, and 17.0 million writing and 21.1 million reading at effort 1 on 35 test recordings, with files a median 3\% larger than ours.

At effort 10 it wrote 0.02 million pixels per second.

\section{Discussion}
The strict rule asks a decoded movie to agree with the original more closely than two recordings of the same activity agree with each other.
A lossy store can meet it only by keeping most of the original noise sample, which limited it near 3 times smaller than raw on the data we tested.
The fair rule replaces the original's own agreement with that of a second recording, and under it a store that keeps every value coarsely passed on $A_1$ of the test half at 20 times smaller than $A_1$.
It follows the way lossy climate data are judged against the natural variability of the climate system \citep{baker2016}.
In microscopy, segmentations of compressed images have been compared in the same spirit with the spread that the noise of the raw image alone causes, estimated from simulated repeats of the image \citep{pomarico2022}.
Rerunning a program on data with added or reversed noise is an established test of spike sorters \citep{barnett2016}, and we apply the same idea to programs that find cells.
One such program, SpecSeg, found 247 of 320 regions in both halves of a session \citep{dekraker2022}.
We found no earlier measurement of how many of their own cells Suite2p or CaImAn find again when only the noise changes.
The Anscombe codec used in the field met the nine measures of the analysis at 4.5 times, and the video codec x265 failed five of them at 20 times, so at that size the verdict depended on how a codec loses information.
At an overlap of 0.5 the Anscombe codec missed two measures as well, and only steps of half the noise met all of them (Table~S6).
A store that keeps only the cells was a median 75.4 times smaller than raw and failed a single condition.
The parts of both stores are not new, since low-rank patches are a simpler form of penalized matrix decomposition \citep{pmd}, decoders that restore the distribution of the input are known from quantization theory \citep{dpq}, and redrawn noise is known from video coding \citep{norkin2018}.
A compressor for X-ray diffraction images also draws the background again with its noise, because the analysis programs read the noise level, and it was judged by the results of two such programs \citep{kieffer2025}.
Telescope movies have been split into a low-rank part, sparse events and a summary of the noise \citep{morii2017}.

\subsection*{Limitations}
\begin{enumerate}
\item The test evidence is repeated evaluation on a fixed benchmark.
The test half was read three times, once for the first store and twice for the second, whose program stayed the same between its two runs. The prospective reading of 39 further recordings answers this in part, since it was read once.
\item The first store was read on 26 December 2026, the second store was chosen on 27 December 2026, its first run on the test half was read on 28 December 2026, and the corrected-noise run was read later the same day.
The second store was therefore judged on recordings whose results with the first one we had seen, although only other recordings were used to design it.
\item It was also chosen with the noise that we corrected later.
Read again with the corrected noise, the recordings that chose it gave the same verdicts at 20, 40 and 80 times, but at 40 times another measure failed (Supplementary Note H).
\item The result holds for the median recording, and a laboratory with a single recording of few cells cannot read a guarantee for that recording from it.
Only 16 of 40 test recordings had all nine differences defined, and nine of those 16 met all nine margins at 20 times.
\item A laboratory-cluster bootstrap and a reading that required both repeats left the pooled verdicts unchanged, with five to seven labs in each endpoint.
\item The typed Blosc rerun raised that baseline from 1.01 to 1.40 times and left the lossless ranking unchanged.
The cause of the ten lossless x265 failures on dataset 001565 is not identified from the deposited code.
\item The verdict on the test half depends on the overlap at which two cells count as the same.
It held at the overlap of 0.8 that we had fixed, and at 0.5 the shares of cells found again were no longer shown to be within the limit.
\item The rule asks for proof that a store is not worse, and with few cells and 40 recordings even a second recording seldom gives it (Table~S7).
That low pass rate of a real repeat is low power of the rule at equality.
\item Clinical trials that must succeed on several endpoints at once lose statistical power in the same way \citep{chuangstein2007}.
Most test recordings hold few cells.
\item Suite2p accepted ten or more in only 14 of them, nine of which are the fly recordings where it did not mark neurons, and CaImAn in only 3.
In an unplanned reading of these alone at 20 times smaller than raw, all five conditions on Suite2p and the fixed masks held, while the cells that CaImAn found again missed the limit (median 0.184, 95\% interval $-0.133$ to 0.503), and three recordings are too few to decide it (Table~S4).
\item On the validation recordings in which a program accepted at least ten cells, 13 for Suite2p and 15 for CaImAn, all nine measures held at 20 times, but these recordings had also chosen the store.
In three of them the regions Suite2p accepted had a median size of one to three pixels and followed single bright frames \citep{dandi000249,dandi000289}, so they were probably not neurons.
\item Without these three all nine measures held as well.
Cell identity in CaImAn \citep{caiman} is the open problem.
\item CaImAn found only 54 to 78\% of its cells again in a second recording at a mask overlap of 0.8, and 86 to 94\% at 0.5, on the two tuning recordings where it accepted more than 100, so the condition asks a store to preserve something the program itself reproduces only in part.
The first store still fell below that level, mostly on camera voltage recordings \citep{zenodo8176722}, which show few and large cells on a different detector.
\item The second store reached it on $A_1$ of the whole test half and of its two-photon recordings at 20 times smaller than $A_1$, and missed it at 40 times with the first noise and on the camera recordings read alone.
The camera readings use the same calcium analysis, so they do not establish that voltage waveforms were preserved.
\item The two programs also read different parts of what a store leaves out, so a layout chosen for one of them did not carry over to the other (Supplementary Note 1).
Whether such a loss matters to a laboratory when traces and events agree is a question these measurements cannot answer.
\item The sizes of the first store count every number its decoder needs and are not those of finished files, while those of the second are.
The lossless codec was not smaller than JPEG XL on the test half, and what it offers there is speed.
\item The second recordings are simulated, and against partly real ones they were too lenient on the new cells of CaImAn, so a store that passes this measure may still add more cells than a real second recording would.
Of the noise of the partly real second recordings, 93 to 95\% is drawn.
\item The store met it against those partly real recordings as well, but these are seven recordings of one laboratory.
The construction assumes Gaussian noise whose covariance the drawn noise matches; remaining shared variation is not shown to act only in a conservative direction.
\item The simulated noise is Gaussian, which does not describe a detector that counts single photons.
There they have to be built by splitting the photons, and on small fields with few photons the rule tests the traces and not the identity of the cells (Supplementary Note 3).
\item We have not run the learned codec with reported rates above 1,000 times \citep{necoda} under the fair rule, because training it on each of the 40 recordings would have taken about 139 GPU hours by our estimate, even with half its published number of epochs.
\item An FFmpeg encoder and decoder for the lossless format pass FFmpeg's own tests, and a Python package writes and reads both formats from arrays, Zarr stores and NWB-Zarr files through hdmf-zarr.
The results are for secondtake 0.1.0, the version frozen before the test.
Version 0.2.0 adds HDF5 NWB files and packet checksums and was not judged under the rule.
The package needs Python 3.12 or newer and a C compiler, on Linux or macOS.
\item Windows is untested.
An independent check of the claims from a clean copy of the repository is planned and has not been done.
\item The next tests are a held-out set of cell-rich recordings from laboratories outside CaVaBench, chosen and frozen before any reading, and more simultaneous recordings of the same activity.
The rule, the benchmark and the code are built so that any laboratory can run both.
\end{enumerate}

The fair rule and CaVaBench give an open, reproducible test for lossy formats.
On noisier copies of 40 held-out recordings, at the mask overlap of 0.8 fixed in advance, only secondtake met it at 20 times among the codecs tested, and it met the rule again on 39 recordings from 17 datasets that no design had seen, frozen before any was analysed.

\section*{Data and code availability}
All recordings are public under the licences given in the reference list.
The benchmark is at \benchrepo.
It fetches the recordings by script, checks them against the frozen checksums, and holds the rules, the analysis scripts, the result tables and the code of every figure.
The codec is at \toolrepo, with the C library, both file formats, the Python package, the command-line program and the FFmpeg patches.

\section*{Ethics statement}
No new experiments were done for this study. All recordings are public movies published by other laboratories.

\section*{CRediT authorship contribution statement}
\textbf{Saifelden Mohamed Ismail:} Conceptualization, Methodology, Software, Validation, Formal analysis, Investigation, Data curation, Writing -- original draft, Writing -- review \& editing, Visualization, Project administration.

\section*{Funding and competing interests}
This work received no funding. It was done independently and received no assistance or support from any department of the University of Bologna. The author declares no competing interests.

\section*{Declaration of generative AI and AI-assisted technologies in the manuscript preparation process}
During the preparation of this work the author used Claude (Opus 5.5 and Opus 5.6, Anthropic) in the experimental design, to write and test the code, to run the analyses, to search the literature and to draft the text.
The author also used Gemini 4 Neon (Google, through Antigravity) to propose ideas, to criticise claims and to check results independently.
After using these tools, the author reviewed and edited the content as needed and takes full responsibility for the content of the published article.

\bibliographystyle{plainnat}
\bibliography{refs}

\clearpage
\section*{Supplementary material}
\setcounter{table}{0}
\renewcommand{\thetable}{S\arabic{table}}
\renewcommand{\theHtable}{S\arabic{table}}
\setcounter{figure}{0}
\renewcommand{\thefigure}{S\arabic{figure}}
\renewcommand{\theHfigure}{S\arabic{figure}}

\subsection*{Supplementary Note 1. Stores tried on the tuning half}
The fair rule judges a decoded movie by whether the analysis finds it no further from the original than a second recording.
A store that kept each cell trace exactly and redrew the rest of the noise gave trace correlations of 0.98 to 0.99 and spike matches of 0.83 to 0.92, above a second recording, at 70 to 100 times smaller than raw on both tuning recordings.
It failed on cell identity, because both tools outlined the cells differently than on the original.
A store with 2 by 2 pixel blocks in the cells' region reached 17.6 and 36.1 times smaller than raw and passed every check on the Shen recording.
On the Allen recording CaImAn matched 48\% of its cells against a bar of 57\%.
A store that kept single pixels with rounding steps three times coarser passed every check on the Allen recording at 29.9 times smaller than raw, with CaImAn exactly at its bar of 57\%.
On the Shen recording it missed the Suite2p bar by one cell, and the same store with 2 by 2 blocks (18.7 times) missed it by two.
These results come from the tuning half only.

The coarser steps cut the stored residual of the Allen recording from 8.78 to 3.41~MB.
Before any analysis, a store had to be at least 15 times smaller than raw on each tuning file and 20 times at their median.
The single-pixel store passed this screen at 15.11 times on the Shen recording, with a median of 22.5 times over the two files.
On the Shen recording Suite2p matched 10 of the original's 33 cells against a bar of 11.
With 2 by 2 blocks it found 20 new cells against a bar of 18.
One or two cells of a single recording therefore decided between these designs, and separating them needs many recordings.

We also varied how the residual between a recording and its low-rank part was stored (Table~\ref{tab:layouts}).
On the Allen tuning recording CaImAn matched 0.477 of the original's accepted components when the residual was stored as 2 by 2 pixel blocks inside the encoder's cell region alone.
It matched 0.511 when 4 by 4 pixel blocks were added over the rest of the frame and 0.517 with 2 by 2 pixel blocks over the whole frame, and a noise-calibrated split of those blocks into single pixels gave 0.506.
Only single pixels over the whole frame in time bins of 1/3~s passed the bar of 0.569, with 0.615.
The same layout in bins of 2~s fell to 0.397, while Suite2p matched 0.552 of its cells there, the highest value of any store and far above a second recording (0.05).
Suite2p thus appeared to use the slow spatial pattern of the residual and CaImAn its changes within a second.
On the Shen recording every layout passed CaImAn, with 0.748 to 0.786 matched, and the size was the binding limit, at 15.9 to 17.6 times smaller than raw against a floor of 15.
These comparisons rest on two recordings and on a bar set by one or two cells, so they show a pattern and do not rank the layouts.

\begin{table}[t]
\caption{Residual layouts on the two tuning recordings.
Each store keeps the low-rank part and draws fresh noise, and the residual between the recording and the low-rank part is stored as block means in time bins.
Layout gives the block side inside the encoder's cell region and over the rest of the frame (none means no residual stored there).
Bins are in frames (Shen 6~Hz, Allen 30~Hz).
Ratio is relative to raw 16-bit data.
Matched is the share of the original's accepted cells or components found again at mask IoU $\geq$ 0.8.
The last row gives the bar, the worse of two simulated second recordings, one of which shared half of its noise with the original.
n.r., not run.}
\label{tab:layouts}
\resizebox{\linewidth}{!}{%
\begin{tabular}{lcrrrrrr}
\toprule
 & & \multicolumn{2}{c}{Ratio} & \multicolumn{2}{c}{Suite2p matched} & \multicolumn{2}{c}{CaImAn matched} \\
Layout (cells / rest) & Bins (Shen / Allen) & Shen & Allen & Shen & Allen & Shen & Allen \\
\midrule
2$\times$2 / none & 3 / 10 & 17.63 & 36.10 & 0.4545 & 0.3646 & 0.7864 & 0.4770 \\
2$\times$2 / 4$\times$4 & 3 / 10 & 17.03 & 34.54 & 0.4545 & 0.3750 & 0.7864 & 0.5115 \\
2$\times$2 / 2$\times$2 & 3 / 10 & 15.88 & 31.20 & 0.4545 & 0.3854 & 0.7864 & 0.5172 \\
2$\times$2 split / 2$\times$2 split & 3 / 10 & 15.88 & 31.18 & 0.4545 & 0.3958 & 0.7864 & 0.5057 \\
1$\times$1 / 1$\times$1 & -- / 10 & n.r. & 22.86 & n.r. & n.r. & n.r. & 0.6149 \\
1$\times$1 / 1$\times$1 & 12 / 60 & 16.37 & 32.73 & 0.4848 & 0.5521 & 0.7476 & 0.3966 \\
\midrule
Second recording, bar & & & & $\geq$ 0.3333 & $\geq$ 0.0521 & $\geq$ 0.7282 & $\geq$ 0.5690 \\
\bottomrule
\end{tabular}}
\end{table}

We later measured what it costs to keep the slow part of the signal, on 15 development recordings that are neither in the validation nor in the test half and with the corrected noise.
A store that kept only low-rank patches and drew the rest again was a median 356 times smaller than raw, and CaImAn found fewer of its cells again than on a second recording (median difference $-0.167$, 95\% interval $-0.250$ to $-0.104$).
Adding the sums over 8 frames of what the patches leave, rounded to 3 standard deviations of the noise, brought this to $-0.024$ ($-0.050$ to $-0.013$) at a median of 88 times.
Coarser steps gave $-0.062$ at 109 times, and sums over 2 by 2 pixels gave $-0.083$ at 179 times.
The second store gave $-0.084$ ($-0.222$ to $-0.048$) on the same recordings at 80 times.
The medians of the other eight measures were above their limits for the three stores with slow sums and for the second store.
We had required all nine medians to be above their limits, so none of these stores was taken further.

\subsection*{Supplementary Note 2. A network fitted to one recording learned only its background}
We also stored a recording as the weights of a small convolutional network trained to output its frames \citep{nerv}, with the noise redrawn on decoding.
The network had 1.42 million parameters and was fitted to the Allen tuning recording, and its weights with the per-pixel noise scales were 181 times smaller than raw.
This size left out the low-rank part of the recording that the decoder used to draw the noise, and with it the store would be about 64 times smaller than raw.
Training stopped when the error reached 1.05 times the noise floor, which happened after 10 epochs.
On fixed cell masks the decoded traces kept 0.3172 of the original traces' variance against a pass range of 0.95 to 1.05.
Their inferred-event F1 score was 0.2000 against a bar of 0.5385, so the store failed before Suite2p or CaImAn were run.
A loss weighted ten times more on the cells' pixels, stopped on their own noise floor, ended training after 14 epochs and raised the kept variance only to 0.4090, with an F1 score of 0.3256.
In both runs the network fitted the background and the mean image before any cell activity.
The cells' signal variance is a few percent of the photon noise in each pixel, so an error averaged over pixels cannot tell a network that learned the cells from one that did not.
A learned store would need a loss computed on the traces the analysis reads.

\subsection*{Supplementary Note 3. Recordings that count single photons}
On the macaque tuning recording \citep{dandi000347}, which counts single photons, a store that kept the light in quarter-photon steps and redrew the detector noise on decoding reached 32 times smaller than raw.
A store that counted every small pulse as a photon reached 96 times with the same detector noise statistics but was further from the original in Suite2p.
A census found that 10 of the 40 test recordings and 4 of the 8 tuning recordings have so few photons per pixel that a single photon stands out from the detector noise.
On three such tuning recordings, a photon store with separate noise histograms for dim and bright pixels kept the detector noise within about 3\% at 23 to 30 times smaller than raw, where the Anscombe codecs reached 6 to 11 times.
On the analog two-photon tuning recordings single photons are not visible in the pixel values, and the photon randomness alone caps a store that keeps every photon at 4 to 9 times.

Each simulated second recording adds a fresh draw of the fitted noise to the original, so it carries twice the original's noise variance (the fitted gain rose from 39.0 to 78.8 on the Shen recording and from 34.2 to 68.6 on the Allen recording).
On three photon-counting fields of 33 by 46 and 25 by 46 pixels with 0.14 to 0.29 photons per pixel per frame \citep{dandi000625}, Suite2p accepted no cell on either second recording of two of the files.
A store that kept every photon count and drew the detector values again, at 23.2 to 30.3 times smaller than raw, kept the fitted gain within 3.2\% and the per-pixel standard deviation within 0.7\% of the original.
It still failed the Suite2p new-cell bar on all three files.
On two of them the bar was zero new cells, which no store that keeps the signal can meet.
We then built the second recording by binomial thinning, which splits each pixel's photon count into two independent half-recordings \citep{thinning}.
Under this construction, the store of one half was no further from that half than the other half was on every measure with power.
Its fixed-mask trace correlation was 0.70 to 0.81 against 0.06 to 0.10 between the halves, and its share of new Suite2p cells was 0.29 to 1.00 against 0.56 to 1.50.
No Suite2p cell was matched in any comparison on these fields, so at 0.07 to 0.14 photons per pixel per frame the rule had no power on cell identity.
Photon-counting recordings need a second recording built in the photon domain, and on small photon-starved fields the fair rule tests trace fidelity but not cell identity.

\subsection*{Supplementary Note 4. The first run of the second store and two further codecs}
This note is a historical reading.
The first run of the second store on the test half used second recordings whose noise was too strong on 17 of the 40 recordings (Methods).
The 40-times verdict in Table~\ref{tab:planned} is from that first noise and was not repeated with the corrected noise.
Table~\ref{tab:planned} gives its result at both sizes.
Two further programs for the verdict, each with its own matching of cells and written from the rule alone, gave the same result for every condition.
In this run the 31 two-photon recordings read alone missed one measure at 20 times, the cells CaImAn found again (median 0.083, lower end of the interval $-0.056$).
In the second run they met it (median 0.167, lower end 0.000).

Table~\ref{tab:codecs} gives the two codecs that are not in Table 2 of the main text, read in the second run with the corrected noise.
We had also read all four codecs with the first noise and our fit of the gain (Methods).
With that noise the Anscombe codec missed one of the nine measures, the cells CaImAn found again (median 0.000, 95\% interval $-0.072$ to 0.063).
Steps of half the noise met all nine, and x265 failed six of them both on the values and on their transform.

The test on simulated recordings is hard on the Anscombe codec where light is scarce.
Its steps are never finer than about a third of a photon, and in the darkest pixels they can be several times the noise of the simulated recording.
The codec then amplifies the noise where the dark level lies near the border between two steps and removes it where the dark level lies near the middle of one.
Below the dark level its steps are even, so this place is set by the value at which the table starts, in our runs the smallest value of the recording.
On two validation recordings \citep{dandi000289}, in which most of the regions Suite2p accepted were single pixels and probably not neurons, the number of regions it found, accepted or not, fell from 1224 to 140 and from 702 to 88.
The fly recordings of \citep{dandi000727} went either way, and the direction was not a property of the recording.
In our two runs, which differ in the simulated noise, Suite2p accepted 77 and 3,234 regions after the codec on one of them, where it accepted 1,457 and 1,429 before.
The codec is not shown to be harmless on the recordings themselves either.
The number of regions changed by 3 and 5\% on the two validation recordings, but only 42 and 45\% of them were found again at an overlap of 0.8, and on three small tuning recordings \citep{dandi000625} it rose from 23 to 28, from 29 to 34 and from 40 to 49.

\begin{table}[t]
\caption{Historical reading: the second store on the 40 test recordings in its first run, with the noise drawn before its correction.
Entries, limits and marks are as in Table 2 of the main text.}
\label{tab:planned}
\centering
\resizebox{\linewidth}{!}{%
\begin{tabular}{llcrrr}
\toprule
Program & Measure & Used & 20 times & 40 times & Limit \\
\midrule
CaImAn & cells found again & 29 & 0.082 (0.000 to 0.367) & 0.000 ($-0.152$ to 0.033)* & $-0.02$ \\
CaImAn & new cells & 29 & 0.146 (0.000 to 0.489) & 0.000 (0.000 to 0.200) & $-0.02$ \\
CaImAn & trace correlation & 26 & 0.196 (0.135 to 0.280) & 0.168 (0.076 to 0.244) & $-0.005$ \\
CaImAn & event F1 & 26 & 0.164 (0.125 to 0.225) & 0.144 (0.027 to 0.204) & $-0.02$ \\
Suite2p & cells found again & 25 & 0.003 (0.000 to 0.032) & 0.000 ($-0.145$ to 0.000)* & $-0.02$ \\
Suite2p & new cells & 25 & 0.247 (0.141 to 0.407) & 0.272 (0.206 to 0.476) & $-0.02$ \\
Suite2p & trace correlation & 19 & 0.453 (0.377 to 0.721) & 0.321 (0.169 to 0.569) & $-0.005$ \\
Suite2p & event F1 & 19 & 0.056 (0.016 to 0.218) & $-0.123$ ($-0.162$ to 0.054)* & $-0.02$ \\
Same masks & trace correlation & 25 & 0.361 (0.306 to 0.813) & 0.295 (0.202 to 0.654) & $-0.005$ \\
\midrule
 & times smaller than raw & 40 & 20.01 & 40.03 & \\
\bottomrule
\end{tabular}}
\end{table}

\begin{table}[t]
\caption{Two further codecs on the 40 test recordings, with the corrected noise.
x265 codes the values after the Anscombe transform at the best quality that is at least 20 times smaller than raw.
The other codec rounds every pixel in steps of half of its own noise standard deviation.
Entries, limits and marks are as in Table 2 of the main text.}
\label{tab:codecs}
\centering
\resizebox{\linewidth}{!}{%
\begin{tabular}{llcrrr}
\toprule
Program & Measure & Used & x265, transform & Steps of half the noise & Limit \\
\midrule
CaImAn & cells found again & 31 & 0.000 (0.000 to 0.132) & 0.250 (0.083 to 0.417) & $-0.02$ \\
CaImAn & new cells & 31 & 0.000 ($-0.250$ to 0.028)* & 0.300 (0.090 to 0.625) & $-0.02$ \\
CaImAn & trace correlation & 25 & 0.140 (0.076 to 0.296) & 0.208 (0.146 to 0.354) & $-0.005$ \\
CaImAn & event F1 & 25 & 0.120 (0.029 to 0.191) & 0.314 (0.266 to 0.453) & $-0.02$ \\
Suite2p & cells found again & 26 & 0.000 ($-0.437$ to 0.000)* & 0.378 (0.335 to 0.770) & $-0.02$ \\
Suite2p & new cells & 26 & $-0.274$ ($-1.576$ to 0.444)* & 0.519 (0.401 to 0.844) & $-0.02$ \\
Suite2p & trace correlation & 21 & $-0.044$ ($-0.053$ to 0.271)* & 0.639 (0.497 to 0.936) & $-0.005$ \\
Suite2p & event F1 & 21 & $-0.310$ ($-0.889$ to 0.000)* & 0.143 (0.056 to 0.393) & $-0.02$ \\
Same masks & trace correlation & 26 & 0.122 ($-0.003$ to 0.238) & 0.383 (0.281 to 0.919) & $-0.005$ \\
\midrule
 & times smaller than raw & 40 & 20.08 & 3.77 & \\
\bottomrule
\end{tabular}}
\end{table}

\begin{table}[p]
\caption{Cells accepted by the two programs on every test and validation recording, counted on the first of the two recordings the fair rule compares, with the corrected noise.
In the run of the first store the regions that Suite2p accepted on the nine recordings of \citep{dandi000727} had a median size of two pixels.}
\label{tab:cells}
\centering
\scriptsize
\renewcommand{\arraystretch}{0.93}
\begin{tabular}{llrr}
\toprule
Dataset & Recording & Suite2p & CaImAn \\
\midrule \multicolumn{4}{l}{Test recordings} \\
\citep{dandi000168} & 7f\_471991\_c01 & 5 & 2 \\
\citep{dandi000168} & 7f\_478346\_c01 & 11 & 6 \\
\citep{dandi000168} & 8f\_471993\_c01 & 36 & 11 \\
\citep{dandi000168} & 8f\_471994\_c01 & 2 & 2 \\
\citep{dandi000168} & 8m\_472179\_c01 & 11 & 4 \\
\citep{dandi000168} & 8m\_479115\_c02 & 18 & 9 \\
\citep{dandi000168} & 8s\_472181\_c01 & 0 & 2 \\
\citep{dandi000168} & 8s\_472182\_c01 & 2 & 3 \\
\citep{dandi000168} & xgf\_471996\_c01 & 6 & 1 \\
\citep{dandi000168} & xgf\_478343\_c01 & 8 & 6 \\
\citep{dandi000454} & rbp4 & 11 & 76 \\
\citep{dandi000454} & vpm556 & 9 & 9 \\
\citep{dandi000727} & fly087\_20200228161226 & 1238 & 5 \\
\citep{dandi000727} & fly089\_20200618081653 & 2554 & 1 \\
\citep{dandi000727} & fly094\_20200620122048 & 2128 & 2 \\
\citep{dandi000727} & fly097\_20200627113329 & 1457 & 2 \\
\citep{dandi000727} & fly098\_20200627130208 & 1925 & 2 \\
\citep{dandi000727} & fly099\_20200627142647 & 1657 & 1 \\
\citep{dandi000727} & fly100\_20200702083849 & 2154 & 2 \\
\citep{dandi000727} & fly101\_20200702100612 & 1499 & 0 \\
\citep{dandi000727} & fly105\_20200704142706 & 1866 & 1 \\
\citep{dandi001559} & 20250531T144231\_obj-1rr4pt0 & 0 & 8 \\
\citep{dandi001559} & 20250531T144639\_obj-17dq2cy & 0 & 0 \\
\citep{dandi001565} & sub-sub-01\_ses-20250831T190851 & 0 & 0 \\
\citep{dandi001565} & sub-sub-02\_ses-20250831T190854 & 0 & 1 \\
\citep{dandi001565} & sub-sub-03\_ses-20250831T190855 & 0 & 0 \\
\citep{dandi001565} & sub-sub-04\_ses-20250831T190857 & 1 & 0 \\
\citep{dandi001565} & sub-sub-05\_ses-20250831T190858 & 0 & 0 \\
\citep{dandi001565} & sub-sub-06\_ses-20250831T190859 & 1 & 3 \\
\citep{dandi001565} & sub-sub-07\_ses-20250831T190901 & 1 & 9 \\
\citep{dandi001565} & sub-sub-08\_ses-20250831T190903 & 1 & 0 \\
\citep{dandi001565} & sub-sub-09\_ses-20250831T190904 & 0 & 0 \\
\citep{dandi001565} & sub-sub-10\_ses-20250831T190905 & 0 & 0 \\
\citep{zenodo8176722} & q6a\_cell1 & 1 & 2 \\
\citep{zenodo8176722} & q6a\_cell2 & 0 & 1 \\
\citep{zenodo8176722} & q6a\_cell3 & 0 & 4 \\
\citep{zenodo8176722} & q6a\_cell4 & 0 & 13 \\
\citep{zenodo8176722} & q6a\_cell5 & 0 & 1 \\
\citep{zenodo8176722} & q6a\_cell6 & 0 & 8 \\
\citep{zenodo8176722} & somarchon & 1 & 6 \\
\midrule \multicolumn{4}{l}{Validation recordings} \\
\citep{dandi000223} & 2282\_k3 & 17 & 51 \\
\citep{dandi000249} & EV06\_k1 & 86 & 92 \\
\citep{dandi000249} & EV104\_k2 & 117 & 15 \\
\citep{dandi000289} & 10\_k1 & 321 & 21 \\
\citep{dandi000289} & 1\_k1 & 850 & 9 \\
\citep{dandi000347} & 131\_k1 & 344 & 208 \\
\citep{dandi000347} & 134\_k3 & 8 & 24 \\
\citep{dandi000402} & 17797\_k3 & 1092 & 214 \\
\citep{dandi000691} & 4mm\_k1 & 27 & 17 \\
\citep{dandi000951} & 210525\_k1 & 0 & 0 \\
\citep{dandi000951} & 210614\_k12 & 0 & 0 \\
\citep{dandi001170} & 124\_k1 & 0 & 0 \\
\citep{dandi001170} & 125\_k4 & 0 & 28 \\
\citep{dandi001462} & mouse02\_k1 & 97 & 54 \\
\citep{dandi001462} & mouse03\_k5 & 27 & 24 \\
\citep{dandi001861} & ACC10\_k1 & 87 & 34 \\
\citep{dandi001861} & ACC11\_k5 & 209 & 40 \\
\citep{dandi002021} & 1019\_k1 & 57 & 142 \\
\citep{dandi002021} & 1028\_k2 & 1 & 34 \\
\bottomrule
\end{tabular}
\end{table}

\begin{table}[t]
\caption{Agreement between two simulated recordings of the same activity on the tuning half, at two limits for the mask overlap.
The first line of each recording repeats Table~1 of the article, where a cell counts as found again from a mask overlap (IoU) of 0.8.
The second line counts the same cells from an overlap of 0.5.
Each entry gives the two pairs of halves.
Cells is the number of cells the program accepted in the first half of each pair.
Again is the share of these cells found in the second half, matched one to one with the highest overlap first, and new is the number of other cells in the second half divided by the cells of the first.
A dash stands where the program accepted no cell in the first half.}
\label{tab:iou}
\resizebox{\linewidth}{!}{%
\begin{tabular}{lrrrrrr}
\toprule
 & \multicolumn{3}{c}{Suite2p} & \multicolumn{3}{c}{CaImAn} \\
Recording & Cells & Again & New & Cells & Again & New \\
\midrule
Allen, mouse, calcium & 95, 104 & 0.06, 0.02 & 1.04, 1.02 & 180, 183 & 0.54, 0.55 & 0.48, 0.46 \\
\quad overlap 0.5 &  & 0.76, 0.68 & 0.35, 0.36 &  & 0.86, 0.88 & 0.17, 0.13 \\
Shen, mouse, calcium & 33, 35 & 0.42, 0.46 & 0.58, 0.49 & 107, 113 & 0.78, 0.72 & 0.27, 0.32 \\
\quad overlap 0.5 &  & 0.64, 0.63 & 0.36, 0.31 &  & 0.94, 0.92 & 0.10, 0.12 \\
Shen, other file & 0, 2 & --, 0.00 & --, 0.50 & 17, 18 & 0.65, 0.56 & 0.24, 0.22 \\
\quad overlap 0.5 &  & --, 0.00 & --, 0.50 &  & 0.76, 0.61 & 0.12, 0.17 \\
Macaque, calcium & 16, 21 & 0.00, 0.10 & 1.06, 0.38 & 8, 10 & 0.00, 0.10 & 1.12, 0.90 \\
\quad overlap 0.5 &  & 0.19, 0.14 & 0.88, 0.33 &  & 0.12, 0.40 & 1.00, 0.60 \\
Fly, voltage & 71, 50 & 0.24, 0.18 & 0.76, 1.16 & 1, 2 & 1.00, 0.50 & 1.00, 0.00 \\
\quad overlap 0.5 &  & 0.42, 0.46 & 0.58, 0.88 &  & 1.00, 0.50 & 1.00, 0.00 \\
\bottomrule
\end{tabular}}
\end{table}

Part of the low agreement comes from the strict match (Table~\ref{tab:iou}).
On the test recordings where the first half has at least one accepted cell, the median share found again rose from 3.1\% at an overlap of 0.8 to 52\% at 0.5 for Suite2p (26 recordings) and from 29\% to 62.5\% for CaImAn (31 recordings), as the mean of the two pairs.
Where it has at least ten, the share rose from 44\% to 60\% for Suite2p (14 recordings) and from 29\% to 68\% for CaImAn (3 recordings).
Without the nine fly recordings of \citep{dandi000727} Suite2p found a median of 17\% of its cells again at 0.5 (17 recordings).

\begin{table}[t]
\caption{The fair rule with cells matched at a mask overlap of 0.5.
Entries are the median difference between a store and a second recording with its 95\% interval, positive when the store is closer to the original.
The limit is $-0.02$ in all four measures, and an asterisk marks an interval that reaches below it.
The other five measures of the rule do not depend on this overlap.
This reading was not planned.}
\label{tab:half}
\resizebox{\linewidth}{!}{%
\begin{tabular}{lrrrr}
\toprule
 & \multicolumn{2}{c}{Suite2p} & \multicolumn{2}{c}{CaImAn} \\
 & Cells found again & New cells & Cells found again & New cells \\
\midrule
\multicolumn{5}{l}{40 test recordings} \\
Second store, 20 times & 0.000 ($-0.024$ to 0.021)* & 0.253 (0.101 to 0.444) & 0.000 ($-0.083$ to 0.112)* & 0.167 (0.020 to 0.250) \\
Second store, 10 times & 0.096 (0.000 to 0.201) & 0.245 (0.210 to 0.443) & 0.000 ($-0.083$ to 0.052)* & 0.125 (0.000 to 0.250) \\
Anscombe codec & 0.096 (0.000 to 0.408) & 0.287 (0.089 to 0.540) & 0.000 ($-0.100$ to 0.000)* & 0.000 ($-0.083$ to 0.136)* \\
Steps of half the noise & 0.294 (0.244 to 0.495) & 0.394 (0.299 to 0.581) & 0.000 (0.000 to 0.138) & 0.125 (0.000 to 0.250) \\
x265 on the values & 0.000 ($-0.577$ to 0.106)* & $-0.601$ ($-2.500$ to 0.333)* & $-0.083$ ($-0.167$ to 0.000)* & $-0.250$ ($-0.715$ to $-0.094$)* \\
x265 on the transform & $-0.028$ ($-0.577$ to 0.033)* & $-0.101$ ($-1.583$ to 0.343)* & 0.000 ($-0.083$ to 0.151)* & 0.000 ($-0.125$ to 0.059)* \\
\midrule
\multicolumn{5}{l}{19 validation recordings} \\
Second store, 20 times & 0.052 (0.010 to 0.085) & 0.176 (0.083 to 0.397) & 0.024 ($-0.006$ to 0.118) & 0.082 (0.038 to 0.124) \\
Second store, 40 times & $-0.077$ ($-0.160$ to 0.000)* & 0.197 (0.030 to 0.404) & $-0.039$ ($-0.064$ to $-0.002$)* & 0.088 (0.000 to 0.176) \\
Second store, 80 times & $-0.151$ ($-0.229$ to $-0.046$)* & 0.255 (0.000 to 0.476) & $-0.110$ ($-0.168$ to $-0.033$)* & 0.164 (0.014 to 0.236) \\
\bottomrule
\end{tabular}}
\end{table}

\begin{table}[t]
\caption{How often a second recording itself meets the fair rule.
The low share of draws in which all nine measures held is low power of the rule at equality.
In each of 2,000 draws the store was replaced by one of the two second recordings, chosen by chance for each recording and program, and judged against the mean of both.
Entries are the share of draws in which a measure held.
A recording in which only one of the two is defined counts as no difference, the kindest choice.
With such recordings left out, all nine measures held in 0, 0, 5 and 1 of the 2,000 draws, in the order of the columns.
Second recordings from two new noise draws on the validation recordings, judged against the mean of these two, held all nine measures in none of 2,000 draws at either overlap, and neither did these two against the mean of the new ones.
This reading was not planned.}
\label{tab:null}
\begin{tabular}{llrrrr}
\toprule
 & & \multicolumn{2}{c}{40 test recordings} & \multicolumn{2}{c}{19 validation recordings} \\
Program & Measure & 0.8 & 0.5 & 0.8 & 0.5 \\
\midrule
Suite2p & cells found again & 1.00 & 0.79 & 1.00 & 0.77 \\
Suite2p & new cells & 0.21 & 0.20 & 0.19 & 0.19 \\
Suite2p & trace correlation & 0.91 & 0.91 & 0.66 & 0.66 \\
Suite2p & event F1 & 1.00 & 1.00 & 0.85 & 0.85 \\
CaImAn & cells found again & 0.75 & 0.60 & 0.76 & 0.61 \\
CaImAn & new cells & 0.49 & 0.41 & 0.15 & 0.15 \\
CaImAn & trace correlation & 0.32 & 0.32 & 0.89 & 0.89 \\
CaImAn & event F1 & 0.89 & 0.89 & 1.00 & 1.00 \\
Fixed masks & trace correlation & 0.52 & 0.52 & 0.99 & 0.99 \\
\midrule
All nine & & 39 of 2,000 & 21 of 2,000 & 15 of 2,000 & 2 of 2,000 \\
\bottomrule
\end{tabular}
\end{table}

\subsection*{Supplementary Note 5. Second recordings from a second detector}
The seven recordings show mouse neurons with GCaMP6f at 30 frames per second in frames of 490 by 490 pixels, and a beam splitter sent 10\% of the light to one detector and 90\% to the other \citep{deepcadrt,zenodo6321543}.
We took every third of the first 3,000 frames.
The recording with less light was the original and went through the same steps as the test recordings.
To obtain a second recording, the movie of the other detector was brought to the brightness of the original with one gain and one offset, and noise was drawn until every pixel had twice the noise variance of the original, as the simulated ones have.
Its activity therefore comes from another detector, but 93 to 95\% of its noise is drawn, and it is only partly real.
The mean pictures of the two detectors correlated at 0.963 to 0.985 after this step, and their noise at $-0.02$ to $-0.03$.
The rule for this comparison was written before any frame was analysed.
A median below the limit of a measure in the first column of Table~\ref{tab:real} means that the simulated second recording is too lenient there.
This happened for the new cells of CaImAn.

\begin{table}[h]
\caption{Simulated and partly real second recordings, and the second store at 20 times smaller than raw, on seven recordings.
Entries are medians of the differences over the recordings with 95\% bootstrap intervals, signed so that higher means closer to the original.
The limit is $-0.02$, and $-0.005$ for the correlations.}
\label{tab:real}
\begin{tabular}{llll}
\toprule
Program & Measure & Simulated less real & Store less real \\
\midrule
Suite2p & cells found again & 0.166 [0.050, 0.357] & 0.561 [0.012, 0.680] \\
Suite2p & new cells & 0.129 [$-0.029$, 0.186] & 0.180 [0.112, 0.573] \\
Suite2p & trace correlation & 0.039 [$-0.015$, 0.050] & 0.141 [0.108, 0.193] \\
Suite2p & event F1 & 0.061 [0.015, 0.089] & 0.174 [0.123, 0.203] \\
CaImAn & cells found again & 0.100 [0.068, 0.174] & 0.183 [0.148, 0.234] \\
CaImAn & new cells & $-0.200$ [$-0.287$, $-0.126$] & 0.084 [$-0.008$, 0.158] \\
CaImAn & trace correlation & 0.018 [0.008, 0.043] & 0.264 [0.200, 0.289] \\
CaImAn & event F1 & 0.059 [0.041, 0.075] & 0.155 [0.114, 0.161] \\
Fixed masks & trace correlation & 0.020 [0.012, 0.041] & 0.069 [0.041, 0.183] \\
\bottomrule
\end{tabular}
\end{table}

\subsection*{Supplementary Table S9. Construction of every recording}
Table~\ref{tab:recordings} lists every recording of the benchmark file \texttt{recordings.tsv}.
The series is the path read in the NWB file, or the TIFF path when the source is a TIFF.
A dash means that the whole frame was kept.
The plane field is the one in that file, and the reader uses the number after the colon as the plane index on the named axis.
The frame step is how many source frames make one kept frame, and frames kept is the length of the array that was stored.
Frames were taken from the first frame on.

\begin{landscape}
{\tiny
\setlength{\tabcolsep}{3pt}
\begin{longtable}{@{}p{1.6cm}p{5.4cm}p{1.8cm}p{8.6cm}p{1.3cm}rp{1.2cm}@{}}
\caption{Dataset, series, plane kept, frame step and frames kept of every recording.}
\label{tab:recordings}\\
\toprule
Half & Recording & Dataset & Series & Plane & Step & Frames \\
\midrule
\endfirsthead
\toprule
Half & Recording & Dataset & Series & Plane & Step & Frames \\
\midrule
\endhead
dev & d000347\_132\_003200 & dandi000347 & acquisition/raw data/data & -- & 1 & 1000 \\
dev & d000566\_fly01 & dandi000566 & acquisition/TwoPhotonSeries/data & -- & 1 & 7308 \\
dev & d000625\_tg19\_21322 & dandi000625 & acquisition/TwoPhotonSeries2/data & -- & 1 & 3944 \\
dev & d000625\_tg19\_21324 & dandi000625 & acquisition/TwoPhotonSeries2/data & -- & 1 & 3945 \\
dev & d000625\_tg19\_21333 & dandi000625 & acquisition/TwoPhotonSeries2/data & -- & 1 & 5211 \\
dev & d000728\_509522931 & dandi000728 & acquisition/MotionCorrectedTwoPhotonSeries/data & -- & 1 & 1000 \\
dev & d001430\_m001\_obj-43j6c1 & dandi001430 & acquisition/TwoPhotonSeries/data & -- & 1 & 1803 \\
dev & d001430\_m001\_ophys & dandi001430 & acquisition/TwoPhotonSeries/data & -- & 1 & 1823 \\
test & d000168\_xgf\_471996\_c01 & dandi000168 & acquisition/Registered movie 0/data & -- & 1 & 1000 \\
test & d000168\_xgf\_478343\_c01 & dandi000168 & acquisition/Registered movie 0/data & -- & 1 & 1000 \\
test & d000168\_7f\_471991\_c01 & dandi000168 & acquisition/Registered movie 0/data & -- & 1 & 1000 \\
test & d000168\_7f\_478346\_c01 & dandi000168 & acquisition/Registered movie 0/data & -- & 1 & 1000 \\
test & d000168\_8f\_471993\_c01 & dandi000168 & acquisition/Registered movie 0/data & -- & 1 & 1000 \\
test & d000168\_8f\_471994\_c01 & dandi000168 & acquisition/Registered movie 0/data & -- & 1 & 1000 \\
test & d000168\_8m\_472179\_c01 & dandi000168 & acquisition/Registered movie 0/data & -- & 1 & 1000 \\
test & d000168\_8m\_479115\_c02 & dandi000168 & acquisition/Registered movie 0/data & -- & 1 & 1000 \\
test & d000168\_8s\_472181\_c01 & dandi000168 & acquisition/Registered movie 0/data & -- & 1 & 1000 \\
test & d000168\_8s\_472182\_c01 & dandi000168 & acquisition/Registered movie 0/data & -- & 1 & 1000 \\
test & d000454\_rbp4 & dandi000454 & acquisition/TwoPhotonSeries/data & -- & 1 & 800 \\
test & d000454\_vpm556 & dandi000454 & acquisition/TwoPhotonSeries/data & -- & 1 & 14873 \\
test & d000727\_fly087\_20200228161226 & dandi000727 & acquisition/TwoPhotonSeriesFunctionalGreen/data & last:24 & 1 & 1000 \\
test & d000727\_fly089\_20200618081653 & dandi000727 & acquisition/TwoPhotonSeriesFunctionalGreen/data & last:24 & 1 & 1000 \\
test & d000727\_fly094\_20200620122048 & dandi000727 & acquisition/TwoPhotonSeriesFunctionalGreen/data & last:24 & 1 & 1000 \\
test & d000727\_fly097\_20200627113329 & dandi000727 & acquisition/TwoPhotonSeriesFunctionalGreen/data & last:24 & 1 & 1000 \\
test & d000727\_fly098\_20200627130208 & dandi000727 & acquisition/TwoPhotonSeriesFunctionalGreen/data & last:24 & 1 & 1000 \\
test & d000727\_fly099\_20200627142647 & dandi000727 & acquisition/TwoPhotonSeriesFunctionalGreen/data & last:24 & 1 & 1000 \\
test & d000727\_fly100\_20200702083849 & dandi000727 & acquisition/TwoPhotonSeriesFunctionalGreen/data & last:24 & 1 & 1000 \\
test & d000727\_fly101\_20200702100612 & dandi000727 & acquisition/TwoPhotonSeriesFunctionalGreen/data & last:24 & 1 & 1000 \\
test & d000727\_fly105\_20200704142706 & dandi000727 & acquisition/TwoPhotonSeriesFunctionalGreen/data & last:24 & 1 & 1000 \\
test & d001559\_20250531T144231\_obj-1rr4pt0 & dandi001559 & acquisition/TwoPhotonSeriesChannel4/data & -- & 1 & 480 \\
test & d001559\_20250531T144639\_obj-17dq2cy & dandi001559 & acquisition/TwoPhotonSeriesChannel4/data & -- & 1 & 480 \\
test & d001565/sub-sub-01\_ses-20250831T190851 & dandi001565 & acquisition/TwoPhotonSeriesGCaMP/data & -- & 1 & 2353 \\
test & d001565/sub-sub-02\_ses-20250831T190854 & dandi001565 & acquisition/TwoPhotonSeriesGCaMP/data & -- & 1 & 1950 \\
test & d001565/sub-sub-03\_ses-20250831T190855 & dandi001565 & acquisition/TwoPhotonSeriesGCaMP/data & -- & 1 & 2342 \\
test & d001565/sub-sub-04\_ses-20250831T190857 & dandi001565 & acquisition/TwoPhotonSeriesGCaMP/data & -- & 1 & 2280 \\
test & d001565/sub-sub-05\_ses-20250831T190858 & dandi001565 & acquisition/TwoPhotonSeriesGCaMP/data & -- & 1 & 2279 \\
test & d001565/sub-sub-06\_ses-20250831T190859 & dandi001565 & acquisition/TwoPhotonSeriesGCaMP/data & -- & 1 & 2275 \\
test & d001565/sub-sub-07\_ses-20250831T190901 & dandi001565 & acquisition/TwoPhotonSeriesGCaMP/data & -- & 1 & 2275 \\
test & d001565/sub-sub-08\_ses-20250831T190903 & dandi001565 & acquisition/TwoPhotonSeriesGCaMP/data & -- & 1 & 2275 \\
test & d001565/sub-sub-09\_ses-20250831T190904 & dandi001565 & acquisition/TwoPhotonSeriesGCaMP/data & -- & 1 & 2275 \\
test & d001565/sub-sub-10\_ses-20250831T190905 & dandi001565 & acquisition/TwoPhotonSeriesGCaMP/data & -- & 1 & 2275 \\
test & z8176722\_q6a\_cell1 & zenodo8176722 & Q6a\_Cell1/dat.tif & -- & 1 & 11957 \\
test & z8176722\_q6a\_cell2 & zenodo8176722 & Q6a\_Cell2/dat.tif & -- & 1 & 4982 \\
test & z8176722\_q6a\_cell3 & zenodo8176722 & Q6a\_Cell3/dat.tif & -- & 1 & 9868 \\
test & z8176722\_q6a\_cell4 & zenodo8176722 & Q6a\_Cell4/dat.tif & -- & 1 & 4982 \\
test & z8176722\_q6a\_cell5 & zenodo8176722 & Q6a\_Cell5/dat.tif & -- & 1 & 4982 \\
test & z8176722\_q6a\_cell6 & zenodo8176722 & Q6a\_Cell6/dat.tif & -- & 1 & 4982 \\
test & z8176722\_somarchon & zenodo8176722 & SomArchon.tif & -- & 1 & 10000 \\
validation & d000223\_2282\_k3 & dandi000223 & acquisition/TwoPhotonSeries/data & -- & 3 & 600 \\
validation & d000249\_EV06\_k1 & dandi000249 & acquisition/TwoPhotonSeries/data & -- & 1 & 1000 \\
validation & d000249\_EV104\_k2 & dandi000249 & acquisition/TwoPhotonSeries/data & -- & 2 & 725 \\
validation & d000289\_10\_k1 & dandi000289 & acquisition/TwoPhotonSeries/data & first:7 & 1 & 1000 \\
validation & d000289\_1\_k1 & dandi000289 & acquisition/TwoPhotonSeries/data & first:6 & 1 & 1000 \\
validation & d000347\_131\_k1 & dandi000347 & acquisition/raw data/data & -- & 1 & 1000 \\
validation & d000347\_134\_k3 & dandi000347 & acquisition/raw data/data & -- & 3 & 1000 \\
validation & d000402\_17797\_k3 & dandi000402 & acquisition/TwoPhotonSeries1/data & -- & 3 & 1000 \\
validation & d000691\_4mm\_k1 & dandi000691 & acquisition/TwoPhotonSeries/data & -- & 1 & 546 \\
validation & d000951\_210525\_k1 & dandi000951 & acquisition/TwoPhotonSeries/data & -- & 1 & 1000 \\
validation & d000951\_210614\_k12 & dandi000951 & acquisition/TwoPhotonSeries/data & -- & 12 & 1000 \\
validation & d001170\_124\_k1 & dandi001170 & acquisition/two\_photon\_series\_FOV1\_channel1/data & -- & 1 & 1000 \\
validation & d001170\_125\_k4 & dandi001170 & acquisition/two\_photon\_series\_FOV1\_channel1/data & -- & 4 & 1000 \\
validation & d001462\_mouse02\_k1 & dandi001462 & acquisition/TwoPhotonSeries/data & -- & 1 & 1000 \\
validation & d001462\_mouse03\_k5 & dandi001462 & acquisition/TwoPhotonSeries/data & -- & 5 & 1000 \\
validation & d001861\_ACC10\_k1 & dandi001861 & acquisition/OnePhotonSeries/data & -- & 1 & 1000 \\
validation & d001861\_ACC11\_k5 & dandi001861 & acquisition/OnePhotonSeries/data & -- & 5 & 1000 \\
validation & d002021\_1019\_k1 & dandi002021 & acquisition/TwoPhotonSeries/data & -- & 1 & 1000 \\
validation & d002021\_1028\_k2 & dandi002021 & acquisition/TwoPhotonSeries/data & -- & 2 & 750 \\
\bottomrule
\end{longtable}}
\end{landscape}

\subsection*{Supplementary Table S10. Penalized matrix decomposition under the fair rule}
\begin{table}[t]
\caption{Penalized matrix decomposition under the fair rule on the test recordings.
The three readings are its defaults (30) on 40 recordings, 20 times (31) on 36 recordings, and its defaults with the noise drawn again (32) on 40 recordings.
Each cell is the median difference over recordings with its interval, and whether the condition held.
Rows are named as in Table 2 of the main text.}
\label{tab:pmd}
\centering
\resizebox{\linewidth}{!}{%
\begin{tabular}{llccc}
\toprule
Program & Measure & its defaults (30) & 20 times (31) & its defaults, noise drawn again (32) \\
\midrule
Suite2p & cells found again & $-0.0312$ [$-0.4421$, $+0.0000$] FAIL & $-0.0312$ [$-0.4421$, $+0.0000$] FAIL & $+0.0000$ [$-0.4374$, $+0.0000$] FAIL \\
Suite2p & new cells & $+0.4193$ [$-1.7500$, $+0.5834$] FAIL & $-0.3663$ [$-1.4722$, $+0.5353$] FAIL & $+0.6183$ [$+0.5200$, $+0.7188$] pass \\
Suite2p & trace correlation & $-0.0543$ [$-0.3653$, $-0.0517$] FAIL & $-0.0543$ [$-0.3653$, $-0.0517$] FAIL & $-0.0490$ [$-0.0541$, $-0.0233$] FAIL \\
Suite2p & event F1 & $-0.5747$ [$-0.9025$, $-0.3177$] FAIL & $-0.5747$ [$-0.9025$, $-0.3177$] FAIL & $-0.5455$ [$-0.8889$, $-0.0712$] FAIL \\
CaImAn & cells found again & $-0.0556$ [$-0.2500$, $+0.0000$] FAIL & $-0.0556$ [$-0.2500$, $+0.0000$] FAIL & $-0.0395$ [$-0.0833$, $+0.0000$] FAIL \\
CaImAn & new cells & $-2.0000$ [$-3.8750$, $-0.5526$] FAIL & $-3.0000$ [$-5.3030$, $-0.8334$] FAIL & $+0.1666$ [$+0.0000$, $+0.3438$] pass \\
CaImAn & trace correlation & $+0.1169$ [$+0.0271$, $+0.1763$] pass & $+0.1075$ [$+0.0195$, $+0.1679$] pass & $-0.0052$ [$-0.0274$, $+0.0320$] FAIL \\
CaImAn & event F1 & $-0.0427$ [$-0.2329$, $-0.0179$] FAIL & $-0.0452$ [$-0.2017$, $-0.0006$] FAIL & $-0.0077$ [$-0.0727$, $+0.0309$] FAIL \\
Same masks & trace correlation & $+0.0260$ [$-0.0321$, $+0.0927$] FAIL & $+0.1632$ [$+0.1237$, $+0.1841$] pass & $-0.0319$ [$-0.0394$, $-0.0135$] FAIL \\
\bottomrule
\end{tabular}}
\end{table}

\subsection*{Supplementary Note G. The first store}
\begin{figure}[t]
\centering
\includegraphics[width=\linewidth]{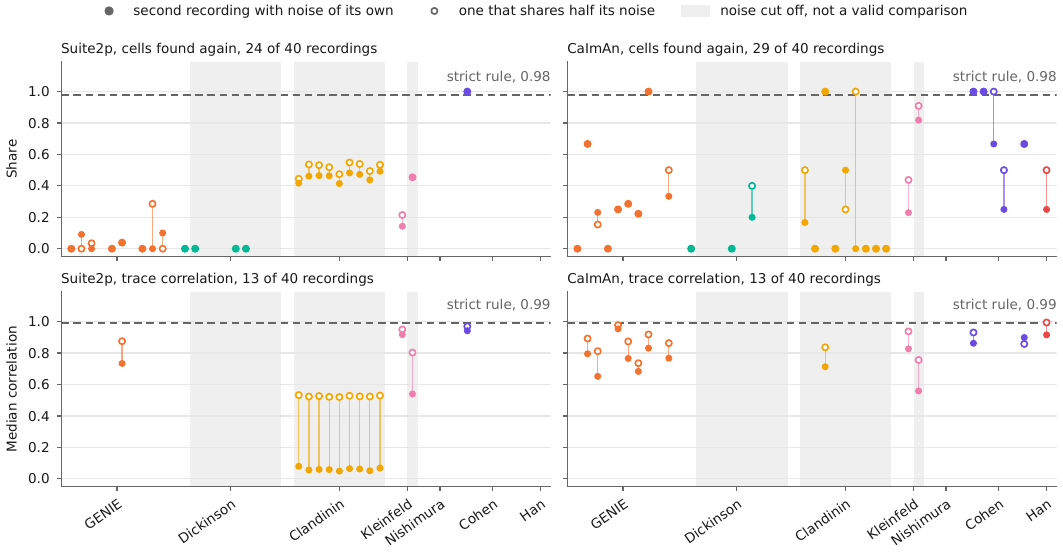}
\caption{\textbf{Historical reading: Suite2p and CaImAn do not repeat their own result on a second recording of the same activity.}
This figure is from the first store, with the noise drawn before its correction.
The upper panels show the share of the original's cells that each program found again in a simulated second recording, and the lower panels the median correlation of the traces of matched cells.
Each position on the horizontal axis is one of the 40 test recordings, grouped by lab, and recordings without a cell to compare have no mark.
Dots are second recordings with noise of their own, and rings are those that share half of their noise with the original, which makes them look too similar.
In the 19 grey recordings the noise was cut off at the dark level, and their values are not a valid comparison.
Dashed lines mark what the strict rule asks of a store.
With independent noise and without the grey recordings, Suite2p found a median of 0\% of its cells again (11 recordings) and CaImAn 25\% (17 recordings), and no trace correlation reached 0.99.
Wherever 98\% of the cells were found again the original had a single cell.}
\label{fig:disagree}
\end{figure}

The 40 test recordings, analysed with the first store, showed the same disagreement of Suite2p and CaImAn on a second recording (Fig.~\ref{fig:disagree}).

Our first lossy store followed the usual description of such a recording, a set of cells on a slow background with noise on top.
It kept up to three components for each cell neighbourhood, a low-rank background fitted patch by patch \citep{pmd,gavish2017} and the pixels around each cell.
The rest of the slow signal was kept as averages over small blocks of pixels and half of the indicator's decay time, and the faster noise was drawn again on decoding.
The designs tried on the tuning recordings before it are described in Supplementary Note 1.

We fixed the store, the analysis settings and the pass rule before any test recording was read, and then ran the store once on all 40 test recordings.
The rule asked for a median size at least 20 times smaller than raw, and for nine measures of the analysis that are no worse than in a second recording (Methods).

\begin{figure}[t]
\centering
\includegraphics[width=\linewidth]{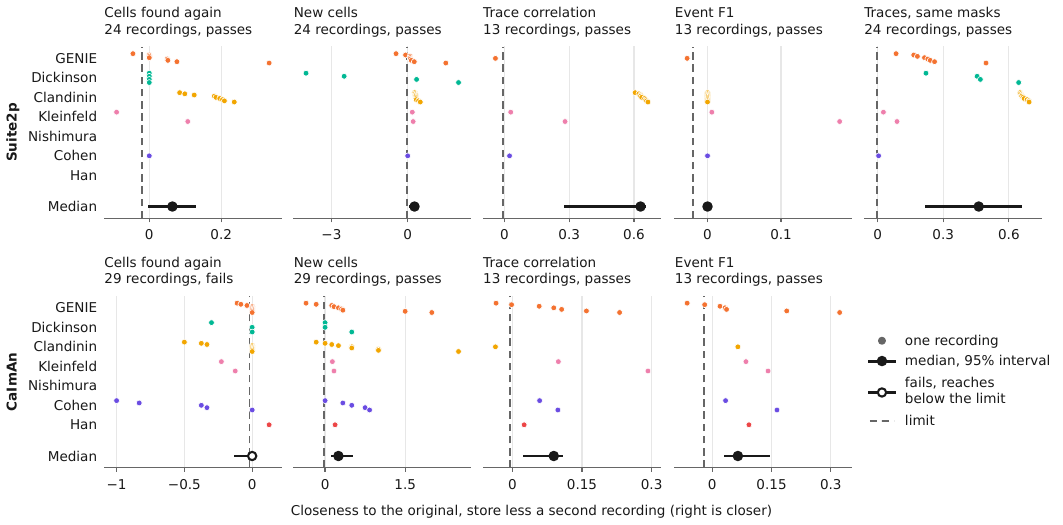}
\caption{\textbf{Historical reading: the first store under the fair rule, recording by recording.}
This figure is the first store, with the noise drawn before its correction.
Each panel is one of the nine measures of the analysis.
A dot is one test recording, in the row and colour of its lab, and gives the store's value less the mean of two simulated second recordings.
The sign of new cells is turned, so that further right is closer to the original in every panel.
The lowest row is the median over recordings with its 95\% bootstrap interval (10,000 resamples), and the dashed line is the limit.
A measure fails when its interval reaches below the limit, and its median is then drawn open.
In 19 of the 40 recordings the noise of the second recordings was cut off, so the figure shows the verdict as it was read and is not a fair test of those recordings.}
\label{fig:first}
\end{figure}

The store failed one of the ten conditions (Table~\ref{tab:test}, Fig.~\ref{fig:first}).
In the median recording CaImAn found as many of the reference's cells again in the store as in a second recording, but the 95\% interval reached 0.125 below it, where 0.02 was allowed.
The loss was largest on the camera voltage recordings \citep{zenodo8176722}, with a median of 0.35 over the six that could be compared, and in three of them CaImAn accepted no component in the decoded movie.
The other nine conditions passed.
The median size was 75.4 times smaller than raw (95\% interval 51 to 108), with a range of 4.2 to 163 times, and 11 of the 40 recordings stayed under 20 times.
A second program for the verdict, written without reading the first, gave the same numbers.

\begin{table}[t]
\caption{The fair rule on the 40 test recordings, one run.
For each measure the difference is the store's value minus the mean of two simulated second recordings, signed so that higher is better.
The table gives the median over recordings with its 95\% bootstrap interval.
A condition passes when the lower end of the interval is at or above the limit.
Used is the number of recordings in which the measure is defined, which needs at least one accepted or matched cell.}
\label{tab:test}
\centering
\resizebox{\linewidth}{!}{%
\begin{tabular}{llrrrrl}
\toprule
Program & Measure & Used & Median & 95\% interval & Limit & \\
\midrule
CaImAn & cells found again & 29 & 0.000 & $-0.125$ to 0.000 & $-0.02$ & fail \\
CaImAn & new cells & 29 & 0.250 & 0.136 to 0.500 & $-0.02$ & pass \\
CaImAn & trace correlation & 13 & 0.089 & 0.025 to 0.106 & $-0.005$ & pass \\
CaImAn & event F1 & 13 & 0.065 & 0.032 to 0.141 & $-0.02$ & pass \\
Suite2p & cells found again & 24 & 0.064 & 0.000 to 0.125 & $-0.02$ & pass \\
Suite2p & new cells & 24 & 0.267 & 0.100 to 0.323 & $-0.02$ & pass \\
Suite2p & trace correlation & 13 & 0.630 & 0.281 to 0.649 & $-0.005$ & pass \\
Suite2p & event F1 & 13 & 0.000 & 0.000 to 0.000 & $-0.02$ & pass \\
Same masks & trace correlation & 24 & 0.462 & 0.221 to 0.654 & $-0.005$ & pass \\
\midrule
 & times smaller than raw & 40 & 75.4 & 51.3 to 107.6 & 20 & pass \\
\bottomrule
\end{tabular}}
\end{table}

Table~\ref{tab:lab} splits the same run by lab.
The median size went from 5.4 times smaller than raw in the brain-wide fly recordings \citep{dandi000727} to 154.7 times in the voltage recordings of single cells with paQuasAr6a \citep{zenodo8176722}.
In the ten mouse recordings of one lab \citep{dandi000168}, none of which had halves that were cut off, the median share of cells found again was at least as high in the store as in a second recording with both programs.

\begin{table}[t]
\caption{The test run by lab, a reading the rule did not ask for.
Cut is the number of recordings whose simulated second recordings were cut off at the dark level, where the comparison with a second recording is not valid.
Times smaller is the median over the recordings with its range.
For each program, used is the number of recordings in which the share of cells found again is defined, followed by the median share in the store and in a second recording (mean of two).}
\label{tab:lab}
\resizebox{\linewidth}{!}{%
\begin{tabular}{lrrrrrrrrrr}
\toprule
 & & & \multicolumn{2}{c}{Times smaller} & \multicolumn{3}{c}{Suite2p, cells found again} & \multicolumn{3}{c}{CaImAn, cells found again} \\
Recordings & Files & Cut & Median & Range & Used & Store & Second & Used & Store & Second \\
\midrule
Mouse, calcium \citep{dandi000168} & 10 & 0 & 72.3 & 35.8 to 112.6 & 8 & 0.08 & 0.03 & 9 & 0.25 & 0.25 \\
Fly, calcium \citep{dandi001565} & 10 & 9 & 110.1 & 14.5 to 132.3 & 4 & 0.00 & 0.00 & 3 & 0.00 & 0.00 \\
Fly, calcium \citep{dandi000727} & 9 & 9 & 5.4 & 4.2 to 6.8 & 9 & 0.68 & 0.50 & 9 & 0.00 & 0.00 \\
Mouse, adaptive optics \citep{dandi000454} & 2 & 1 & 41.0 & 19.0 to 63.0 & 2 & 0.32 & 0.32 & 2 & 0.42 & 0.60 \\
Mouse, cortex \citep{dandi001559} & 2 & 0 & 94.4 & 71.8 to 117.1 & 0 & -- & -- & 0 & -- & -- \\
Camera, paQuasAr6a \citep{zenodo8176722} & 6 & 0 & 154.7 & 140.5 to 163.1 & 1 & 1.00 & 1.00 & 5 & 0.00 & 0.83 \\
Camera, SomArchon \citep{zenodo8176722} & 1 & 0 & 71.1 & -- & 0 & -- & -- & 1 & 0.50 & 0.38 \\
\bottomrule
\end{tabular}}
\end{table}

Some of the passed conditions rest on recordings in which Suite2p did not mark neurons.
In the nine fly recordings of one lab \citep{dandi000727} it accepted 1,366 to 2,710 regions with a median size of two pixels.
In one of them a single pixel carried more than half of a region's signal in 94\% of its brightest frames.
These nine were 9 of the 24 recordings behind the Suite2p conditions on cells and 9 of the 13 behind those on traces and events, and they had the smallest size ratios, 4.2 to 6.8.
In an unplanned reading without them, the Suite2p conditions on new cells, traces and events failed as well.
CaImAn accepted a median of 3 cells in the 29 recordings where it accepted any, so in most of them a single cell changed the share by more than a tenth.

After the verdict we found two faults in the simulated second recordings.
One of the two shared half of its noise with the reference, which made the rule stricter than intended.
In 19 of the 40 recordings the dark level was so close to zero that the subtracted noise was cut off there, and neither half was then a valid recording.
CaImAn's condition also failed with the independent half alone and on the 21 recordings without this cut-off, so the verdict did not change.
No value of the 19 recordings should be read as the result of a fair test, and both faults have been corrected since.
A third fault, found after the second store had been run, made the rule too lenient on 17 of the 40 recordings (Supplementary Note H).
It cannot have caused the failure, but the nine conditions that passed were not read again with the corrected noise.

\subsection*{Supplementary Note H. History of the readings}
We then measured how often Suite2p and CaImAn repeat their own result on a second recording of the same activity, and made this the standard for a lossy store.
For a recording $X$ we drew Gaussian noise $e$ with the noise variance of each pixel and the correlation between neighbouring pixels, both estimated from the differences of successive frames.
The two halves were $A_1 = X + e$ and $A_2 = X - e$.
We built a benchmark of 48 public recordings, measured the lossless baselines on all of them, and wrote a lossless predictive codec.
One store that keeps the cells and redraws the noise was run on the 40 test recordings and failed that standard on one of ten conditions.
A second store, which keeps every value with a coarse step, was chosen on 19 further recordings and written as a program with a documented file format.
Every lossy store was built from $A_1$, the recording with added noise.
It met the standard on these noisier copies of the test recordings at 20 times smaller than $A_1$, where the Anscombe codec used in the field met the same measures of the analysis at 4.5 times.
At 20 times two conditions failed when cells were matched at a mask overlap of 0.5.
The test half was read more than once, so these readings are repeated evaluation on a fixed benchmark.

When the first store was run on the test half, the second comparison was $A_3 = X - e'$ with another draw $e'$, which shares half of its noise with $A_1$.
The pairs of Table 1 are two complete pairs, each with its own reference.
For the first store, for the choice of the second one and for its first run on the test half, the correlation of $e$ came from one power spectrum of the whole frame.
After that run we compared the drawn noise with the recording's own in sums over blocks of pixels, where the own noise was measured by third differences of successive frames.
For single pixels the two variances agreed within 1.2\% on all 40 test recordings.
Over blocks of 8 by 8 pixels, about the size of a cell, the drawn variance was a median 1.07 times the recording's own (range 0.97 to 2.49) and more than 1.10 times on 17 recordings.
It was a median 1.08 times the own on the tuning recordings (range 1.05 to 1.38) and 1.21 times on the 19 validation recordings (0.91 to 17.2), with more than 1.10 times on 2 and 12 of them.
The spectrum of a whole frame also holds whatever flickers or moves in a few places, and noise drawn from it carries this to every place.
The noise of the two halves is then negatively correlated, which makes them less alike than two recordings and the rule too lenient.
After the last run on the test half we read the tuning and validation recordings of Table 1 and Table~\ref{tab:second-store} again with the corrected noise.
On one of these 27 recordings the noise of the two halves correlated at $-0.11$ over blocks of 8 by 8 pixels, where we had set $-0.10$ as the limit, and every verdict is the same without it.

\subsubsection*{Choice of the second store}
The 19 validation recordings were selected from file headers alone.
They hold raw 16-bit values of more than 400 frames and come from datasets whose labs are not in the test half.
Eleven of them have, some after keeping only one frame in several, transients shorter than three frames, because 27 of the 40 test recordings are that fast.
For each version we counted, measure by measure, the share of the recordings on which the store lay within the limits of the fair rule, and a version was as good as its smallest share.
The better version was to be used, and no test recording was to be read again if its smallest share stayed below 0.65.

\subsubsection*{The program and its prototype}
The second store was designed as a prototype in NumPy, and the files reported here were written by a C program.
Before any held-out recording was read with it, the program had to agree with the prototype on the 19 validation recordings under four conditions that were written down first.
At least 99.9\% of the decoded values had to lie within one count of the prototype's when both started from the same stored numbers.
Every file had to reach the requested size and decode to the same movie on two machines.
None of the nine medians could be lower than the prototype's by more than the limit of the fair rule, and the same had to hold for means over four draws of the random offsets.
An earlier form of this last condition made no allowance for chance and failed three times.
Two equal programs would have failed it about once in five times, so we replaced it by one that also asks for a difference of more than twice its standard error, which is a softer condition.
The comparison found two errors in the program.
It measured the noise filters from too few frames on the 7 recordings with more than 65,536 pixels per frame, and it took the outer points of a band's distribution from the nearest value where the prototype interpolates, which moved two points of one recording by more than the condition allows.
Both were repaired, and all 19 recordings were run again after each repair.

\subsubsection*{The two runs on the test half}
The test half was read more than once.
The first store was run on 26 December 2026 under a rule written that day.
The second store was chosen on 19 validation recordings on 27 December 2026 with the noise drawn before its correction.
The sizes that the first run of the second store could read were fixed on 27 December 2026.
The C program was compared with the prototype under a rule written on 27 December 2026.
The first run of the second store on the test half used a rule written on 27 December 2026 and was read on 28 December 2026.
After that run the noise was found too strong, and a second run with corrected noise used a rule written on 28 December 2026 at 12:40.
These readings are repeated evaluation on a fixed benchmark.
The rule for the first run was written before any test recording was read with the second store, and it named the claim (20 times smaller than raw), the order of the sizes, the noise draws and the treatment of crashes and of files that cannot reach a size.
The hashes of the program, of all scripts and of the lists of files were recorded first, and the scripts refused to run when one of them had changed.
A larger size was admitted only when at least 65\% of the validation recordings lay within the limits in every measure, which let in 40 times and not 80 times.
Before anything was read we gave a pass at 20 times a probability of 70\% and a pass at 40 times one of 30\%, which we had lowered from 45\% after the last validation run.
No program crashed, and every file reached both sizes.
The script that collects the results was stopped once, before it had computed anything, by a restart of the service it ran in.
It was started again unchanged and read the results once.

The second run used the corrected noise with the same recordings, random seeds, program, settings and limits.
Its rule was written before the run as well, and it fixed what this paper would say if the conditions held at 20 times, at 10 times only, or at neither.
We gave a pass at 20 times a probability of 50\%.
Before any analysis was read, the noise of the two halves of every pair had to correlate at no less than $-0.10$ over blocks of 8 by 8 pixels.
The lowest value was $-0.03$, against $-0.28$ on a recording of the first run.
On one of the two recordings made without laser light the frames differ by a stripe pattern that this noise model does not draw, and the verdict is the same without it.
With the corrected noise the nine measures of the store at 20 times moved by a median of 0.09 or less over the recordings, and only the trace correlation in CaImAn moved by more than chance ($-0.010$, 95\% interval $-0.026$ to $-0.002$).

\subsubsection*{Lossless checks moved from the main text}
The Python mapping of that pipeline preserved every bit in synthetic tests of both pixel layouts and all five shifts.
The code does not record FFmpeg's negotiated pixel format or intermediate checksums, so it cannot identify conversion or libx265 as the cause of the ten failures.
Passing typed 16-bit arrays to Blosc with the same settings raised its median compression from 1.01 times to 1.40 times, and all 40 test recordings were restored exactly.
Blosc won on none of them, JPEG XL remained the best baseline on 37, and secondtake still beat the best baseline on 25.

\subsubsection*{The earlier run of today's codecs}
These codecs had been run on the test half once before, with the first noise and with the package's own estimates of the gain and the dark level, made on $A_1$.
The Anscombe codec then failed three of the nine measures, the cells found again, the new cells and the events of Suite2p, at a median 4.2 times smaller than raw.
The estimator is not made for a copy with twice the noise and with values below zero, so we repeated the run with our fit, with which the codec did better.
In the first run the search for the quality of x265 had also ended early on 13 of 80 files, which were then up to 63 times and in one case 5,124 times smaller than raw.

\subsubsection*{Choice on the 19 validation recordings}
The first store lost cells in the pixels it had chosen not to keep, so the second one kept every pixel value and stored it with a coarse step.
Each pixel was centred and divided by its own noise, the noise was made white by short filters along both image axes, and the components of every 32 by 32 pixel patch that rose above the edge of white noise were stored separately \citep{pmd,gavish2017}.
What remained went through a Haar transform over 8 frames and was rounded with a step that was smallest for slow changes and largest for fast ones.
A dither of 32 offsets known to both ends was added before rounding, and the decoder mapped the values of each temporal band back to the distribution they had in the original \citep{dpq}.
The offsets come from a seed of the block, and the later mapping is nonlinear, so independence of the rounding error from the signal is the aim of that construction and is not shown here as a measured property.
The step was the smallest at which a recording became 20 times smaller than raw.

Two versions of this design came out of the tuning recordings (Methods), and we chose between them on 19 validation recordings.
These 19 recordings are files neither version had seen, from labs not in the test half, and one dataset (DANDI 000347) also gave a tuning recording \citep{dandi000223,dandi000249,dandi000289,dandi000347,dandi000402,dandi000691,dandi000951,dandi001170,dandi001462,dandi001861,dandi002021}.
The validation set belongs neither to the tuning half nor to the test half of the benchmark.
The rule for this choice was written before the run.
The version we kept was as close to the original as a second recording, within the limits of the fair rule, on 82 to 100\% of these recordings depending on the measure, against 71 to 100\% for the other version.
This choice was made with the noise drawn before its correction (Methods).
A second program for the choice, written without reading the first, gave the same shares.

\begin{figure}[!tp]
\centering
\includegraphics[width=0.5\linewidth]{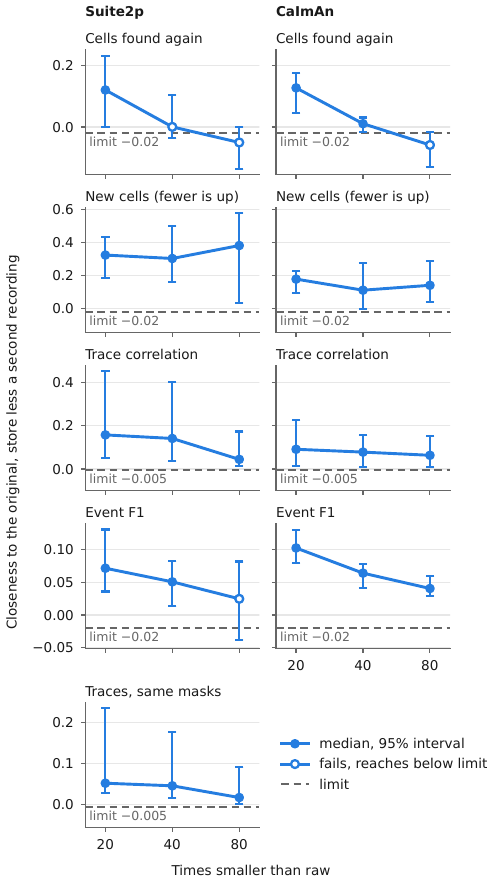}
\caption{\textbf{Closeness to the original against file size for the second store on the 19 validation recordings.}
Each point is the median over recordings of the store's value less the mean of two simulated second recordings, with its 95\% bootstrap interval.
Higher is closer to the original in every panel, and the sign of new cells is turned for this.
Zero is as close as a second recording, the dashed line is the limit, and points are open where the interval reaches below it.
The vertical scale differs between rows, and the second recordings carry the corrected noise (Methods).}
\label{fig:size}
\end{figure}

We then wrote the store as a C program and read its finished files on the same validation recordings at 20, 40 and 80 times smaller than raw (Table~\ref{tab:second-store}, Fig.~\ref{fig:size}).
All ten conditions of the fair rule held at 20 times.
At 10 times the nine analysis conditions held as well; the original size condition of the rule remains 20 times.
At 40 times one failed, the share of cells that Suite2p found again.
Two earlier readings had used second recordings with the noise drawn before its correction (Methods).
In the first, on files from an earlier state of the program with two errors that we have repaired since, 40 times passed.
In the second, with the same program as here, it failed on the cells that CaImAn found again (median 0.000, 95\% interval $-0.059$ to 0.051).
On these recordings 40 times therefore lay at the edge of what the rule accepts.
At 80 times three measures failed, the cells found again in both programs and the events of Suite2p.
At 20 times the variance of the cells' traces was a median 1.001 of the original's, with a range of 0.916 to 1.077 over the 15 recordings with cells, and the noise of a pixel stayed within 1.3\% on all 19.
Because the validation recordings selected the design, these results are not a test of it.

The fair rule compares a store with the original and does not say how far either lies from the activity itself.
The simulated second recordings allow that comparison, because the noise of the second one is present neither in the original nor in the store.
Measured this way, the noise of a cell's trace against the true signal was a median 1.09 times that of the original at 20 times smaller (95\% interval 1.01 to 1.09, 15 recordings) and 1.13 times at 40 (1.07 to 1.15).
The largest value on a single recording was 1.38 at 20 times and 1.54 at 40 times.
With the noise drawn before its correction the median at 20 times had been 1.00.

\begin{table}[t]
\caption{The second store on the 19 validation recordings, which chose it, read from finished files at three sizes.
Each entry is the median over recordings of the store's value less the mean of two independent second recordings, with its 95\% interval, and higher is better.
A measure passes when the lower end of its interval is not below the limit.
Used is the number of recordings on which the original has the cells a measure needs.
Where no cell of the store overlapped one of the original by 0.5, its trace and event values count as 0.
Entries that fail are marked with an asterisk.
The second recordings carry the corrected noise (Methods).
On one recording from a head-mounted microscope that noise was still slightly too strong, and every verdict in this table is the same without this recording.}
\label{tab:second-store}
\centering
\resizebox{\linewidth}{!}{%
\begin{tabular}{llcrrrr}
\toprule
Program & Measure & Used & 20 times & 40 times & 80 times & Limit \\
\midrule
CaImAn & cells found again & 16 & 0.128 (0.044 to 0.176) & 0.010 ($-0.016$ to 0.031) & $-0.059$ ($-0.131$ to $-0.018$)* & $-0.02$ \\
CaImAn & new cells & 16 & 0.179 (0.093 to 0.228) & 0.112 ($-0.001$ to 0.278) & 0.141 (0.043 to 0.291) & $-0.02$ \\
CaImAn & trace correlation & 16 & 0.091 (0.013 to 0.225) & 0.078 (0.008 to 0.155) & 0.063 (0.007 to 0.151) & $-0.005$ \\
CaImAn & event F1 & 16 & 0.103 (0.079 to 0.131) & 0.064 (0.042 to 0.079) & 0.041 (0.030 to 0.059) & $-0.02$ \\
Suite2p & cells found again & 15 & 0.121 (0.000 to 0.234) & 0.000 ($-0.037$ to 0.105)* & $-0.051$ ($-0.138$ to 0.000)* & $-0.02$ \\
Suite2p & new cells & 15 & 0.324 (0.183 to 0.434) & 0.303 (0.162 to 0.502) & 0.382 (0.036 to 0.580) & $-0.02$ \\
Suite2p & trace correlation & 14 & 0.158 (0.050 to 0.454) & 0.141 (0.038 to 0.401) & 0.044 (0.014 to 0.173) & $-0.005$ \\
Suite2p & event F1 & 14 & 0.072 (0.036 to 0.131) & 0.051 (0.013 to 0.082) & 0.025 ($-0.038$ to 0.082)* & $-0.02$ \\
Same masks & trace correlation & 15 & 0.052 (0.028 to 0.235) & 0.046 (0.018 to 0.177) & 0.018 (0.002 to 0.091) & $-0.005$ \\
\midrule
 & times smaller than raw & 19 & 20.01 & 40.03 & 80.10 & \\
\bottomrule
\end{tabular}}
\end{table}

\subsubsection*{The 40-times reading and the first noise on the test half}
Two sizes were read in a fixed order, 20 times smaller than raw as the claim and 40 times only if 20 passed.
At 20 times all ten conditions held, and at 40 times three failed, the cells found again in both programs and the events of Suite2p (Table~S2).
That 40-times verdict used the noise drawn before its correction.

After this run we measured the noise of the simulated second recordings and found it too strong.
Summed over 8 by 8 pixels, about the size of a cell, it had more than 1.10 times the variance of the recording's own noise on 17 of the 40 recordings.
Such second recordings are less alike than real ones, which made the rule too lenient.
We corrected the noise, wrote down how each outcome would be reported, and ran the same program on the 40 recordings again.
Whether the remaining shared variation of the corrected noise makes the rule stricter is not shown for these analysis measures (Methods).
The size of 40 times had failed with the first noise and was not run again, and 10 times was added.
This second run is a further reading of the same 40 recordings.

\subsubsection*{Paired comparison with the Anscombe codec}
The files of our store were a median 4.5 times smaller than its files (95\% interval 4.0 to 5.0, range 2.3 to 5.7).
They were smaller and not closer to the original.
In the traces and the events of CaImAn the Anscombe codec lay closer to it, by a median of 0.024 (95\% interval 0.016 to 0.068) and 0.105 (0.049 to 0.162), and in the other seven measures the paired difference was not distinguishable from zero.
On the recordings themselves, which have half the noise variance of the copies tested here, the codec had reached a median of 6.2 times, and 20 times is a median 3.2 times smaller than that (95\% interval 2.8 to 4.4, 36 recordings).

\subsubsection*{Lossless codec on the test half}
Our own lossless codec predicts each pixel from the mean of its last 8 frames and from its neighbours in the present and the two previous frames, and it codes the error with probabilities that adapt to the brightness of the pixel (Methods).
It is written in C and returned all 8 tuning recordings and all 40 test recordings bit for bit.
On the test half, on which it was run once after its format was fixed, it was a median 1.01 times smaller than the best baseline of each recording (95\% interval 0.99 to 1.02, range 0.92 to 1.09) and was the smaller one on 25 of 40.
Its median size was 1.87 times smaller than raw, against 1.83 for JPEG XL.
It did best on the six camera recordings with paQuasAr6a \citep{zenodo8176722}, with a median margin of 1.05, and it lost on nine of the ten fly recordings with frames of 96 by 64 or 128 by 64 pixels \citep{dandi001565}.
On the tuning half the margin had been a median 1.09 (range 0.97 to 1.26), so most of that gain did not carry over, and both fall short of our target of 1.5 times.
A newer version of JPEG XL at efforts 7, 9 and 10 did not change the comparison.
Its files were a median 1.01 times the size of ours at each of them, and ours were the smaller ones on 22 to 27 of the 40.

\subsubsection*{Overlap 0.5 on the tuning half}
Part of this comes from the strict match.
At a mask overlap of 0.5 the shares on the Allen recording were 68 to 76\% and 86 to 88\%, so most of these cells were found again with a different mask (Table~S5).
Each half carries twice the noise variance of the recording it was made from, so two real recordings would probably agree better than these halves.

\subsubsection*{Noise, trace variance and weak-cell height with the excluded recordings}
The noise of a pixel stayed within 0.6\% of the original on 39 of the 40 recordings at 20 times and was 7\% higher on one of the two recordings made without laser light \citep{dandi001559}.
The variance of the cells' traces was a median 1.01 times the original's (range 0.94 to 1.09, 26 recordings).
Against the true signal, the noise of a cell's trace was a median 0.98 times that of the original (95\% interval 0.85 to 1.02) at 20 times smaller, with a largest value of 1.12.
Three recordings were left out after we had seen their values, an unplanned exclusion, because the regions that Suite2p accepted there had a median size of one to three pixels and followed single bright frames \citep{dandi000249,dandi000289}.
With them the median for the strongest cells was 99.7\%, for the middle group 95.3\% and for the weakest 105.6\%, with 95\% intervals of 55.4 to 98.3 and 93.8 to 156.9 for the last two.

\subsubsection*{Further readings of the held-out verdict}
On the 19 validation recordings all four measures held, but the cells CaImAn found again missed the limit (0.019, $-0.033$ to 0.118) once we left out the recording whose simulated noise was still too strong (Table~\ref{tab:second-store}).
We then repeated the analysis of these 19 recordings at 20 times with two new draws of the simulated noise.
All nine measures held again at the overlap of 0.8, and at 0.5 the cells CaImAn found again missed the limit (0.020, $-0.023$ to 0.042).
At 10 times all nine measures held at the overlap of 0.8, and at 0.5 the cells that CaImAn found again missed the limit (0.000, $-0.083$ to 0.052).

The rule is stricter than its name suggests.
We put one of the two second recordings, drawn by chance for each recording and program, in the place of the store and repeated this 2,000 times.
All nine measures held in 39 of these draws at the overlap of 0.8 and in 21 at 0.5, and on the validation recordings in 15 and 2 (Table~S7).
Second recordings from the two new draws, judged on the validation recordings against the mean of the earlier two, held all nine measures in none of 2,000 draws at either overlap.
A missed limit alone does not show that a store is worse than a second recording.

Four of the seven recordings that fell short had two or three cells, so that a single cell decided the measure.
Suite2p accepted ten or more cells in 14 of the 40, nine of which are the fly recordings where it did not mark neurons, and CaImAn in 3.
A reading of the recordings with at least ten accepted cells was named on 29 December 2026 as a reading beside the verdict, and the numbers of that reading on the test half were computed after the corrected look.
On the nine fly recordings Suite2p again marked 1,238 to 2,554 regions, whose traces correlated at only 0.04 to 0.06 between two recordings of the same activity.
These nine lift the median trace correlation of Suite2p in Table 2, and in an unplanned reading without them all ten conditions still held at 20 times.

We had fixed in advance that the 31 two-photon recordings and the 7 camera voltage recordings would also be read separately, beside the verdict.
The two recordings made with the laser blocked belong to neither group.
The two-photon recordings alone met all ten conditions at the overlap of 0.8 and at 0.5 missed the same two as all 40 (Suite2p 0.000, 95\% interval $-0.026$ to 0.042, CaImAn 0.000, $-0.167$ to 0.188).
The analysis used here is the calcium pipeline of Suite2p and CaImAn, with an event measure of matched suprathreshold samples, and it does not measure spike waveform, polarity or bandwidth of a voltage recording.

\subsection*{Supplementary Note I. Long recordings}
For the long recordings we stored only the components above the edge of white noise and the statistics of the remaining noise, once over the whole length and once over the first 1000 frames.
We also asked whether a longer recording gives a smaller file when only the components of the whole recording are kept and all other noise is drawn again.
This store is not secondtake at 20 times, which keeps every pixel with a coarse step.
On eight recordings of 12,328 to 16,384 frames, cut to at most 256 by 256 pixels \citep{dandi000347,dandi000402,dandi000483,dandi000617,dandi000691,dandi000728,dandi001170,dandi001462} it did not.
Such files were a median 308 times smaller than raw over the whole length and 323 times over the first 1000 frames.
The number of components above the noise grew with the length on every recording, 2.0 to 6.8 times, so a longer recording showed more structure and did not store the same structure more cheaply.
The traces and events of the cells found again came closer to the original with length.
The cells themselves did not, and fewer were found again than in a second recording, by a median of 0.13 in Suite2p (95\% interval 0.08 to 0.20) and 0.20 in CaImAn (0.01 to 0.42).

\end{document}